\documentclass[a4paper,noclassification,notoc,openfonts]{nubank-report}
\input{paper-layout}
\usepackage{nubank-diagrams}
\usepackage{needspace}
\usepackage{placeins}
\usepackage{float}
\AtBeginEnvironment{thebibliography}{\raggedright\interlinepenalty=10000}
\pretocmd{\section}{\Needspace{9\baselineskip}}{}{}
\makeatletter
\pretocmd{\subsection}{\if@nobreak\else\Needspace{6\baselineskip}\fi}{}{
  \PackageError{nuformer}{Subsection page guard failed}{Check heading definition.}}
\makeatother
\title{NuFormer 2.0}
\subtitle{The next generation of finance foundation models}
\shorttitle{NuFormer 2.0}
\reporttype{Technical Report}
\date{10 November 2026}

\team{\noindent Nubank\hyperlink{cover-author-note}{%
  \textcolor{nuPurple700}{\textsuperscript{1}}}}

\abstract{%
We present \textbf{NuFormer 2.0}, a family of financial foundation models that learns from sequential user events to predict customers' future financial outcomes. A shared task-conditioned decoder supports 40 prediction targets across five categories (default, delinquency, spending, balances, and loss severity) for different products, populations, and prediction horizons. The largest configuration, NuFormer 2.1, reaches \textbf{2 billion} parameters and a \textbf{32K}-token context window, approximately \textbf{6×} the parameter count and \textbf{16×} the context length of our previously published NuFormer 1.0.

We train NuFormer 2.0 using next-token prediction on financial histories and parallel token prediction for numerical outcomes. With 2.1, we scaled this training setup to an estimated \textbf{9 trillion} token positions across pretraining and fine-tuning. Our new models combine Gated DeltaNet (GDN) linear attention with softmax attention. Compared with full-attention models, they train faster on long sequences and achieve better predictive performance.

From NuFormer 1.0 in 2025 through 2.1, gains in Brazilian credit-card risk prediction sum to approximately \textbf{3.4 AUC percentage points, or 6.8× our typical annual gain reference}. NuFormer 2.0 is now also improving risk prediction in markets such as Colombia and Mexico. Our 2.0 training stack \textbf{more than triples model FLOPs utilization} compared with the 1.0 stack, reaching \textbf{nearly 40\%} on Blackwell GPUs and increasing our training throughput by \textbf{2.7×}. Distilling the 2.0 teacher into NuFormer 2.0 Mini delivers \textbf{4.4× higher production sequence-inference throughput} with \textbf{3.8× fewer sequence-model parameters} and little change in predictive quality.

NuFormer 2.0 brings language-model-scale training to finance. It unlocks foundation models for best-in-class financial prediction in any country where Nubank operates, from our established business in Brazil to our fast-growing operations in Colombia.}

\titlefooter{}

\makeatletter
\apptocmd{\ps@nubank}{\fancyfoot[L]{}}{}{%
  \PackageError{nuformer}{Could not clear the report footer}{Check the toolkit page style.}}
\makeatother
\begin{document}
\newgeometry{textwidth=160mm,top=10mm,bottom=14mm,headheight=16pt,headsep=7.5mm,footskip=7mm,hcentering}
\begingroup
\fontsize{10}{12}\selectfont
\setlength\parskip{4pt plus 1pt minus 1pt}
\maketitle
\vspace{1.2mm}
\noindent\begin{minipage}{\linewidth}
  \begingroup
\newcommand{\coversize}[1]{\fontsize{#1}{#1}\selectfont}%
\newcommand{\coverdisplay}{\fontseries{mb}\selectfont}%
\begin{tikzpicture}[nu diagram,x=1mm,y=1mm,
  every node/.style={inner sep=0,outer sep=0,text=nuUV},
  heading/.style={anchor=west,font=\coverdisplay\coversize{14}},
  gloss/.style={anchor=west,font=\coversize{8.2},text=nuGrey700},
  event/.style={anchor=west,font=\coversize{9.25}},
  target/.style={anchor=west,font=\fontseries{eb}\selectfont\coversize{9.5}},
  value/.style={anchor=base west,font=\coverdisplay\coversize{23.5},text=nuPurple},
  label/.style={anchor=base west,font=\fontseries{eb}\selectfont\coversize{9.3},text=nuPurple}]
\path[use as bounding box] (0,12) rectangle (152,83.2);
\fill[white] (0,12) rectangle (152,83.2);
\begin{scope}[yshift=6.2mm]
\node[heading] at (.3,72.6) {One customer history};
\node[heading] at (82.3,72.6) {40 targets across 5 categories};
\draw[nuGrey300,line width=.6pt] (2.4,65.1) -- (2.4,37.8);
\foreach \y/\day/\ev in {62.7/2/Card purchase,53.7/7/Money transfer,44.7/23/Loan repayment}{
  \filldraw[fill=white,draw=nuGrey600,line width=.65pt] (2.4,\y) circle[radius=.94];
  \node[gloss] at (5.8,\y) {\day{} Jul};
  \node[event] at (16.3,\y) {\ev};
}
\draw[nuGrey600,line width=.68pt] (2.4,37.9) .. controls (2.4,35) and (3.35,34.6) .. (6.1,34.6) -- (36.4,34.6)
    .. controls (45.8,34.6) and (45.2,53.5) .. (54.5,53.5);

\coordinate (decoder) at (62.0,53.5);
\draw[nuPurple300,line width=.58pt] (62.0,53.5) ++(126:9.9) arc[start angle=126,end angle=234,radius=9.9];
\draw[nuPurple300,line width=.58pt] (62.0,53.5) ++(54:9.9) arc[start angle=54,end angle=-54,radius=9.9];
\fill[nuPurple] (decoder) circle[radius=7.8];
\begin{scope}[shift={(decoder)}]
  \foreach \j in {-1,0,1}{
    \draw[white,line width=.75pt] (-3.45,{-1.4+1.6*\j}) .. controls (-.22,{-1.4+1.6*\j}) and (.22,{1.4+1.6*\j}) .. (3.45,{1.4+1.6*\j});
  }
\end{scope}
\node[font=\fontseries{eb}\selectfont\coversize{9.1}] at (62,39.7) {Shared decoder};
\node[font=\coversize{8},text=nuGrey700] at (62,35.4) {Task prompt};

\foreach \yc/\n/\ncol/\name in {
   65.0/7/7/{Card default},
   56.8/8/8/{Loan delinquency},
   48.6/5/5/{Average card spending},
   40.4/18/9/{Interest-bearing card balance},
   32.2/2/2/{Card loss severity}}{
   \draw[nuPurple,line width=.65pt] (69.6,53.5)
       .. controls (75.0,53.5) and (76.5,\yc) .. (81.4,\yc);
   \foreach \k in {1,...,\n}{
     \pgfmathsetmacro{\xx}{83.35+1.36*mod(\k-1,\ncol)}
     \pgfmathsetmacro{\yy}{\yc+.8*(ceil(\n/\ncol)-1)-1.6*int((\k-1)/\ncol)}
     \fill[nuPurple] (\xx,\yy) circle[radius=.56];
   }
   \node[target] at (97.0,\yc) {\name};
   \node[anchor=east,font=\fontseries{eb}\selectfont\coversize{9.5},text=nuPurple] at (151.5,\yc) {\n};
}
\end{scope}
  \draw[nuGrey300,line width=.55pt] (0,31.2) -- (152,31.2);
  \foreach \x/\metric/\metriclabel in {
    0/{6×}/{Model parameters},
    32/{16×}/{Context window},
    62.5/{9T}/{Tokens},
    81.3/{2.7×}/{Training throughput},
    116.9/{39.3\%}/{MFU on Blackwell GPUs}}{
    \node[value] at (\x,20.6) {\metric};
    \node[label] at (\x,14.8) {\metriclabel};
  }
\end{tikzpicture}
\endgroup%
\par
  \captionsetup{justification=raggedright,singlelinecheck=false,labelsep=period,skip=2mm}
  
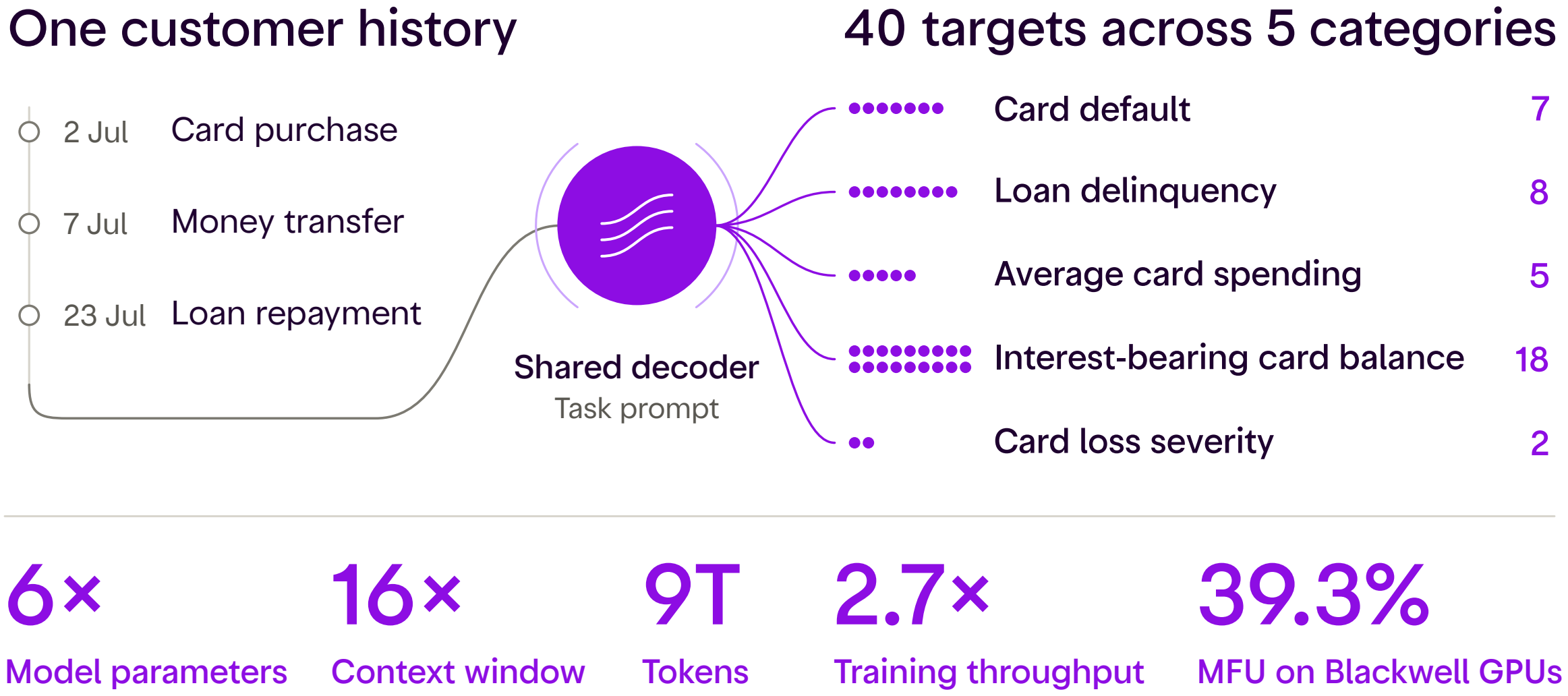
\captionof{figure}{\textbf{NuFormer 2.0} uses a shared decoder to model \textbf{40 financial prediction targets} from sequential user events.
    Where NuFormer 1.0 (\citeauthor{braithwaite2026nuformer}, \citeyear{braithwaite2026nuformer}) fine-tuned a separate prediction system for each task, 2.0 uses task prompts to tell a shared decoder which outcome to predict from the same customer history.
    NuFormer 2.0 also expands model size and context length and increases training throughput.}
  \label{fig:abstract-overview}
\end{minipage}\par
\par\vspace{1.4mm}
\noindent{\color{nuGrey300}\rule{24mm}{0.5pt}}\par\vspace{0.8mm}
\begingroup
\newcommand{\CoverEmail}[1]{\href{mailto:#1}{#1}}
\fontsize{8.5}{10.3}\selectfont\color{nuGrey900}
\setlength{\parskip}{0pt}
\setlength{\tabcolsep}{0pt}
\renewcommand{\arraystretch}{0.91}
\noindent\hypertarget{cover-author-note}{}\textsuperscript{1}\enspace
See the \hyperlink{paper-authors}{\textcolor{nuPurple700}{full author list}} on the final page.\par
\vspace{1mm}
\noindent\begin{minipage}[t]{82mm}
  \textbf{Corresponding authors}\par\vspace{0.6mm}
  \noindent\begin{tabular}{@{}l@{\hspace{2mm}}l@{}}
    Aman Gupta & \CoverEmail{aman.gupta@nubank.com.br}\\
    Shao Tang & \CoverEmail{tang.shao@nubank.com.br}\\
    Daniel Braithwaite & \CoverEmail{daniel.braithwaite@nubank.com.br}
  \end{tabular}
\end{minipage}\hspace{1.5mm}%
\begin{minipage}[t]{76.5mm}
  \textbf{Corporate inquiries}\par\vspace{0.6mm}
  \noindent\begin{tabular}{@{}l@{\hspace{2mm}}l@{}}
    Johannes Tyralla & \CoverEmail{johannes.tyralla@nubank.com.br}\\
    Daniel Silva & \CoverEmail{daniel.ribeiro@nubank.com.br}\\
    Rohan Ramanath & \CoverEmail{rohan.ramanath@nubank.com.br}
  \end{tabular}
\end{minipage}\par
\endgroup

\clearpage
\endgroup
\restoregeometry

\section{Introduction}\label{sec:1}

\subsection{Motivation}

Foundation models for text, images, and video have advanced rapidly in recent years. Their strong performance across downstream tasks raises two related questions for structured financial prediction: \textbf{how broadly can models trained on customer event histories be reused across tasks, products, and markets, and does predictive quality improve with more training data, larger models, and longer customer histories?}

\begin{figure}[t!]
  \centering
  \includegraphics{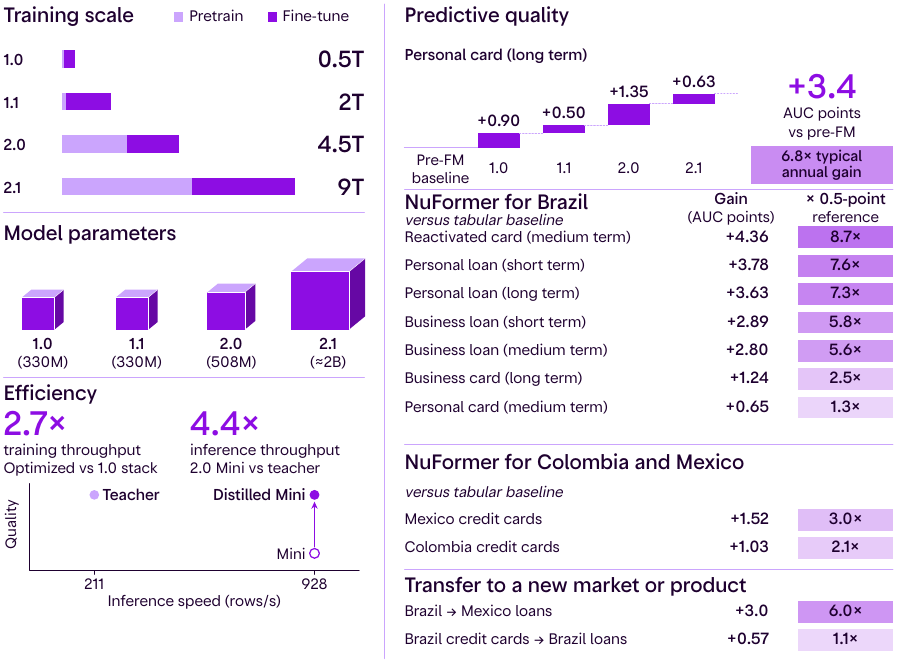}
  \caption{\textbf{Foundation models deliver gains across generations, products, and markets.} T = trillion, split between pretraining and fine-tuning. M and B denote million and billion parameters. Product rows compare NuFormer-derived features with tabular-only baselines. Cross-market arrows indicate the direction of model-weight transfer. Destination models are trained and evaluated using local data. Loan gains are measured against the lending baseline in each destination market. Gains are AUC percentage points. Shaded multiples use our common 0.5-point annual-gain reference.}
  \label{fig:intro-results}
\end{figure}

We present NuFormer 2.0, a family of financial foundation models that uses next-token prediction to learn from customer sequence data. A task prompt tells the shared decoder which outcome to predict from the same customer history (Figure~\ref{fig:abstract-overview}). Our experiments suggest that larger models and more training examples can improve predictive quality (Figure~\ref{fig:results-scale}). The largest configuration, NuFormer 2.1, reaches \textbf{2 billion parameters and a 32K-token context window}, approximately \textbf{6× the parameter count and 16× the context length} of published NuFormer 1.0 \citep{braithwaite2026nuformer}. Drawing on more than a decade of financial activity at Nubank, we scaled 2.1 training to approximately \textbf{9 trillion financial tokens} (Figure~\ref{fig:intro-results}). NuFormer 2.0 supports 40 classification and regression tasks, improving production risk prediction in Brazil, Colombia, and Mexico, and supporting reuse across products and geographies, including adapting a Brazilian credit-card model to personal loans within Brazil and adapting Brazil-trained models for credit-card risk prediction in Colombia and loan risk prediction in Mexico.

\subsection{From NuFormer 1.0 to 2.0}

Figure~\ref{fig:intro-results} traces the progression from NuFormer 1.0 through 1.1, 2.0, and 2.1. Section~\ref{sec:3} describes how the decoder architecture changed (Figure~\ref{fig:model-architecture}). Across these generations, we expanded training data and customer histories, overhauled the model, improved predictive quality, and increased training efficiency and inference throughput (Figures~\ref{fig:intro-results} and~\ref{fig:training-mfu}).

\begin{figure}[tbp]
  \centering
  \includegraphics{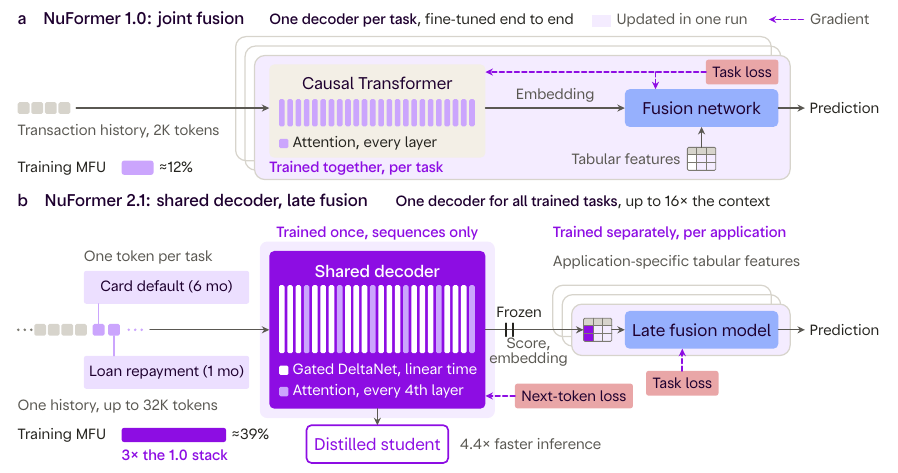}
  \caption{\textbf{NuFormer 1.0 fine-tunes one prediction system per task.} In NuFormer 2.1, the decoder is frozen during late-fusion training. Shading shows which components are trained together. Dashed arrows show which components each loss updates. With late fusion, a change to tabular features requires retraining only the fusion model. Model FLOPs utilization (MFU) rose from about 12\% on the 1.0 training stack to nearly 40\% on 2.0. Hardware, software and model configuration also changed (Figure~\ref{fig:training-mfu}).}
  \label{fig:intro-v1-v2}
\end{figure}

\textbf{Modeling and data representation.} NuFormer 1.0, introduced by \citet{braithwaite2026nuformer}, jointly fine-tuned a causal Transformer and a modified DCNv2 tabular network~\citep{wang2021dcnv2} for a target task. In 2.0, we invest substantial compute up front to train the shared decoder on large volumes of customer sequence data. An application can then keep the decoder fixed and train a separate predictor that combines its scores or embeddings with application-specific tabular features. We call this late fusion (Figure~\ref{fig:intro-v1-v2}). Appendix Figure~\ref{fig:appendix-fusion-comparison} compares the two fusion approaches in detail. Our 2.0 models interleave Gated DeltaNet linear attention~\citep{yang2025gated,hatamizadeh2026gateddeltanet2} with softmax attention. Hybrid linear attention allows us to train faster at long sequence lengths and helps the model achieve higher quality (Appendix~\ref{app:hybrid-speed} and Section~\ref{sec:8}).

The shared prediction interface supports 40 classification and regression targets, with task prompts specifying what the decoder should predict. Numerical outcomes are predicted in one forward pass using the same token-based interface (Section~\ref{sec:regression-targets}). This common token-based formulation allows us to use training and inference methods developed for decoder-only language models. With 40 targets already supported, we see substantial room to expand the range of financial decisions NuFormer can inform.

NuFormer 2.1 draws on \textbf{24 financial data sources}, up from five in 1.0. This extends coverage to borrowing, repayment, investment activity, account balances, and credit-bureau records (Table~\ref{tab:data-v1-v2}).

\textbf{Predictive quality and transfer.} Since we introduced NuFormer 1.0 in 2025, successive versions through 2.1 have improved Brazilian credit-card risk prediction. Starting with 1.0’s improvement over the pre-foundation-model (pre-FM) baseline, the reported gains sum to approximately \textbf{3.4 AUC percentage points}, or \textbf{6.8×} our typical annual gain reference (Figure~\ref{fig:intro-results}). Across the production tasks summarized in Figure~\ref{fig:intro-results}, our models improve on task-specific tabular baselines by \textbf{0.65--4.36 AUC percentage points}. Foundation models also improve credit-card risk prediction in Colombia and Mexico. The transfer learning results are also strong across products and markets. Within Brazil, a model trained on credit-card histories transfers to personal loans. Across markets, Brazil-trained models transfer to credit-card risk prediction in Colombia and loan risk prediction in Mexico (Figure~\ref{fig:intro-results} and Table~\ref{tab:country-foundation-baselines}).

\textbf{Training efficiency and throughput.} Scaling NuFormer to larger models and longer customer histories required advances across the training stack. We integrate PyTorch's fully sharded data parallelism~\citep[FSDP2;][]{zhao2023fsdp,pytorch2026fsdp2} and context parallelism~\citep{liu2023ringattention} with the optimizer, loss computation, data delivery, and recovery paths needed for long-context training (Figure~\ref{fig:training-parallelism}). The optimized training stack delivers \textbf{2.7× the throughput of the 1.0 training stack} (Figure~\ref{fig:intro-results}). Our hybrid model reaches \textbf{nearly 40\% model FLOPs utilization} on Blackwell GPUs (Figure~\ref{fig:training-mfu}; \citealp{patnia2026mfu}).

Distilling the 2.0 teacher into NuFormer 2.0 Mini delivers a \textbf{3.8× reduction in sequence-model parameters} and \textbf{4.4× higher production sequence-inference throughput}, with little change in predictive quality (Figure~\ref{fig:intro-results} and Section~\ref{sec:deployment}). We deployed Mini for credit-card risk prediction. We study both sequence-model distillation (Section~\ref{sec:10}, Figure~\ref{fig:final-suite-test-throughput}b) and complete-system distillation (Figure~\ref{fig:compression-deployment}).

\FloatBarrier

\section{Related work}\label{sec:related-work}

\paragraph{Training scale for financial prediction.}
Recent financial foundation models include Visa's TREASURE~\citep{yeh2026treasure}, Stripe's Payments Foundation Model~\citep{stripe2025payments}, Mastercard's large tabular model~\citep{flinter2026mastercard}, and Plaid's transaction and sequential foundation models~\citep{plaid2026transaction,plaid2026sequential}. NuFormer 2.1 uses approximately 5 trillion token positions for financial pretraining and 4 trillion for fine-tuning (Table~\ref{tab:data-capacity}). Revolut's PRAGMA reports a 207B-token corpus~\citep{ostroukhov2026pragma}, while JPMorgan Chase's Large Payments Model (LPM) reports pretraining on up to 400B tokens~\citep{raman2026lpm}. Figure~\ref{fig:model-training-scale} places these quantities alongside the reported base-training volumes of Reflection's Beam (24.75T, including mid-training)~\citep{reflection2026beam}, NVIDIA's Nemotron 3 Super (25.05T, including context extension)~\citep{nvidia2026nemotron3super}, Z.ai's GLM-5 (approximately 28.5T)~\citep{glm5team2026glm5}, Alibaba's Qwen3-Next (15T)~\citep{qwen2025qwen3next}, and Meta's Llama 4 Maverick (approximately 22T)~\citep{meta2025llama4}.

\paragraph{Representing and selecting financial histories.}
TabBERT reconstructs masked fields in synthetic card transactions~\citep{padhi2021tabformer}, and CoLES matches segments of the same customer history~\citep{babaev2022coles}. LLM4ES encodes transactions as text~\citep{shestov2025llm4es}, while LATTE uses text summaries to train a transaction encoder~\citep{fadeev2025latte}. NuFormer 1.0 combines structured fields with transaction descriptions~\citep{braithwaite2026nuformer}. In a fixed window, recent purchases can crowd out an older loan repayment. NuFormer 2.0 allocates tokens by source, then orders the selected events by time.

\paragraph{Joint prediction and cross-market transfer.}
EventGPT uses next-event probabilities to estimate whether a customer will make a given type of transaction for the first time the following month~\citep{burakov2026eventgpt}. TransactionGPT also trains on labeled outcomes~\citep{dou2025transactiongpt}. On MBD-mini, combining sequence and tree predictions improved product-purchase ranking over trees alone~\citep{relvas2026boosting}. NuFormer 1.0 jointly tuned its decoder and tabular model for each target~\citep{braithwaite2026nuformer}. PRAGMA fits predictors or adapters for new tasks~\citep{ostroukhov2026pragma} and LPM adapts to predict eventual approval after payment retries~\citep{raman2026lpm}. Featurespace reused a pretrained encoder and fit fraud classifiers at three issuers in new markets~\citep{skalski2023purchasing}. NuFormer 2.0 combines task-conditioned prediction with application-specific late fusion. Task prompts let one checkpoint serve multiple prediction targets. We separately evaluate how models trained in Brazil adapt to other products and markets (Section~\ref{sec:predictive-performance}).

\paragraph{Long histories and inference cost.}
As histories grow, Gated DeltaNet keeps a fixed-size state \citep{yang2025gated}, while full attention gives direct access to earlier events. Olmo Hybrid demonstrated state tracking and recall on synthetic sequences~\citep{merrill2026olmohybrid}. Our 2.0 models, including Mini, follow the Qwen3-Next pattern of three Gated DeltaNet layers followed by one full-attention layer, repeated up to each model’s depth (Table~\ref{tab:decoder-configurations})~\citep{qwen2025qwen3next}. We compare full attention with Gated DeltaNet and Kimi Delta Attention hybrids~\citep{kimi2025linear} on financial histories (Appendix Figure~\ref{fig:results-architecture}).

WeChat Pay caches customer embeddings for fraud scoring~\citep{li2025panther}. At Tencent, a teacher with access to later activity supervises a risk model used at sign-up~\citep{liu2025horizon}. For daily credit scoring, we select a smaller decoder using hardware-aware search based on Puzzle~\citep{bercovich2025puzzle}. Replacing the decoder changes the embeddings used by the tabular model, so we distill both the token predictions and the final risk score~\citep{smallcreditmodels}.

\section{Data and representation}\label{sec:2}

\subsection{Data sources}

NuFormer 1.0 learned from five sources of sequential user events. The NuFormer 2.1 configuration retains these sources and adds 19 more, for a total of 24. These sources extend each user's history beyond financial transactions to include other customer actions, events and profile data, such as loans and repayments, app security events, investments, account balances and bureau reports (Table~\ref{tab:data-v1-v2}).

Data pipelines read records in their native formats and preserve the fields that describe each activity, from loan installments on a credit operation to periodic snapshots of account balances. We combine the available records into one chronological history for each user and prediction date. Training configurations can use a subset of these sources.

NuFormer 1.0 averaged 14 tokens per event \citep[Appendix~A]{braithwaite2026nuformer}. Its 2,048-token context window could accommodate about 146 events. NuFormer 2.1 extends this window to 32K, enough for over 2,000 events at the same average token density. The number retained depends on the user's activity, the mix of sources and the length of each encoded record.

\begingroup
\setlength{\intextsep}{4pt}
\begin{table}[H]
  \centering
  \captionsetup{position=bottom}
  \includegraphics{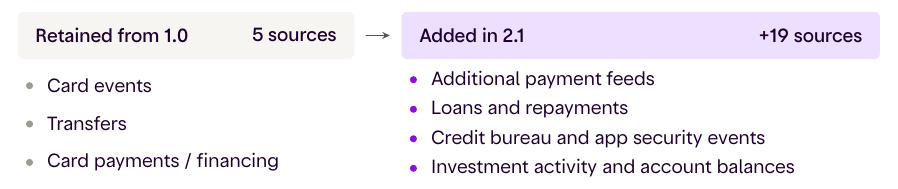}
  \caption{Financial data sources in NuFormer 1.0 and 2.1. NuFormer 2.1 expands from five to 24 sources, covering a broader range of customer activity and financial information.}
  \label{tab:data-v1-v2}
\end{table}
\endgroup
\FloatBarrier
\vspace{-8pt}

\subsection{Event representation}

Following NuFormer 1.0 \citep{braithwaite2026nuformer}, we use special tokens for common financial-event fields and encode descriptions as text. Some experiments use a tokenizer trained on financial data with byte-pair encoding. Others extend an open-source tokenizer with the same types of financial-event tokens (Section~\ref{sec:open-weight-models}). In Figure~\ref{fig:data-representation}b, separate tokens encode payment direction and amount range, while the merchant name is encoded as text. Each event carries an age token, the time between the event and the prediction date, measured the same way for every source.

\subsection{History selection}

\begin{figure}[H]
  \centering
  \includegraphics{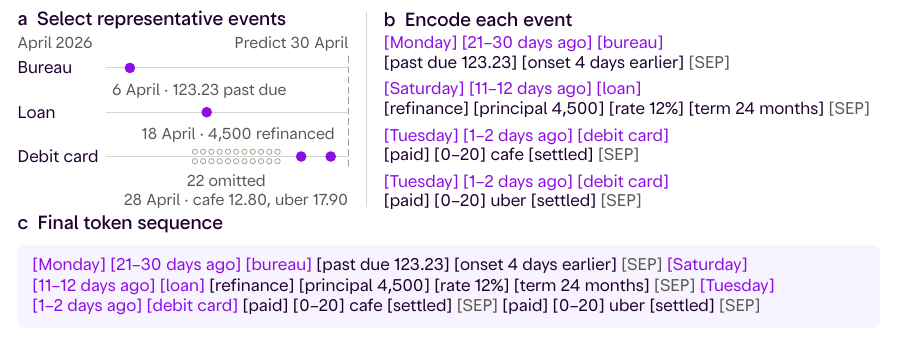}
  \caption{\textbf{From customer records to model input.} Events from different sources are selected, encoded as tokens and combined into one compact customer history.}
  \label{fig:data-history}
  \label{fig:data-representation}
\end{figure}

Figure~\ref{fig:data-history}a illustrates how we allocate the token budget across sources to prevent frequent events from crowding out other information. We encode each retained event (Figure~\ref{fig:data-history}b), then order the events chronologically. Common special tokens shared by consecutive events are encoded once, while each event retains its individual details (Figure~\ref{fig:data-history}c).

\FloatBarrier

\subsection{Training scale}

Each sample captures a customer's history at a prediction date. We pretrain 2.1 on shorter sequences, then fine-tune on longer histories.

Table~\ref{tab:data-capacity} summarizes training scale across four NuFormer versions. More training examples and longer sequences increase the estimated training volume from roughly 0.5 trillion tokens in 1.0 to 9 trillion in 2.1. Of that total, roughly 5 trillion tokens are used for pretraining and 4 trillion for fine-tuning. The increase from 2.0 to 2.1 comes from doubling both context windows, allowing the model to use more history per customer.

\begingroup
\setlength{\intextsep}{6pt}
\begin{table}[htbp]
  \centering
  \captionsetup{position=bottom}
  \includegraphics[trim=0 6mm 0 0,clip]{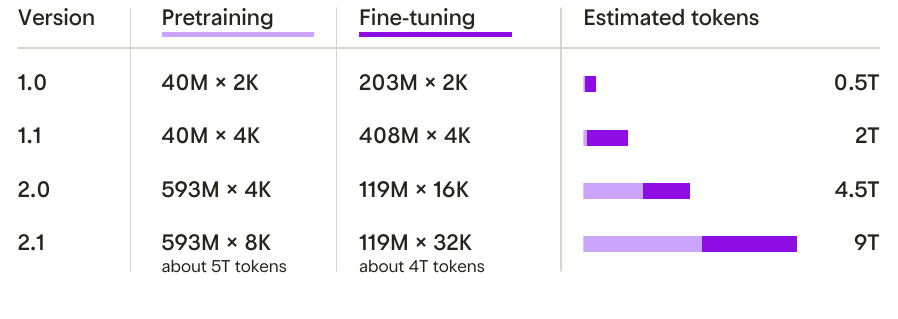}
  \caption{Training scale across NuFormer versions. Samples $\times$ context length; T denotes trillion.}
  \label{tab:data-capacity}
\end{table}

Figure~\ref{fig:model-training-scale} compares NuFormer 2.1's training scale with other financial foundation models and general-purpose LLMs. Our scaling experiments show consistent improvements in validation AUC with larger token budgets across the tested model sizes (Section~\ref{sec:results-ablations}). We estimate that additional internal data could bring the potential training volume to approximately \mbox{50 trillion tokens}.

\begin{figure}[H]
  \centering
  \includegraphics[trim=0 2mm 0 7mm,clip]{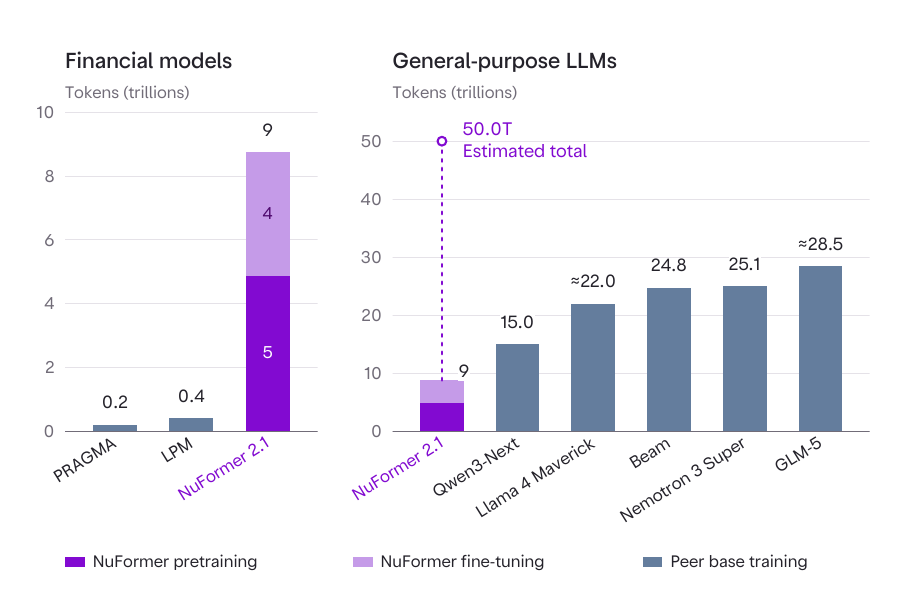}
  \caption{\textbf{Training scale across financial models and general-purpose LLMs.} NuFormer pretraining and fine-tuning are shown separately; peer bars show base training. The dotted extension to 50T shows the estimated total with additional internal data.}
  \label{fig:model-training-scale}
\end{figure}
\endgroup

\clearpage

\section{Model architecture}\label{sec:3}
\subsection{Architecture}\label{sec:v2-overview}\label{sec:architecture}
\begin{figure}[H]
  \centering
  \renewcommand{\thesubfigure}{\Alph{subfigure}}
  \captionsetup[subfigure]{hypcap=true}
  \begin{subfigure}[t]{\linewidth}
    \phantomcaption\label{fig:model-backbones}
    \includegraphics[width=\linewidth]{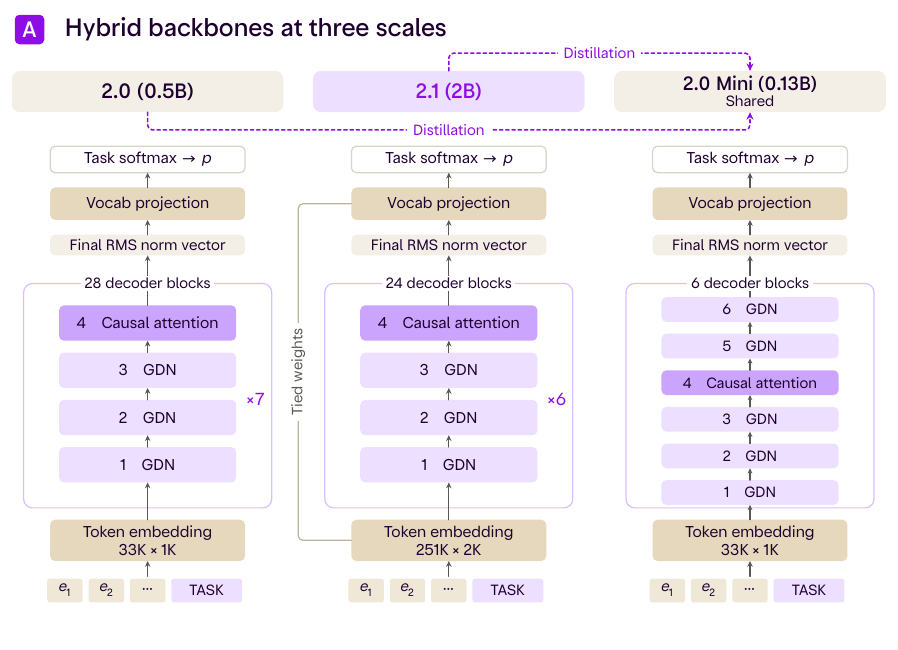}
  \end{subfigure}\par\nointerlineskip
  \begin{subfigure}[t]{\linewidth}
    \phantomcaption\label{fig:model-late-fusion}
    \includegraphics[width=\linewidth]{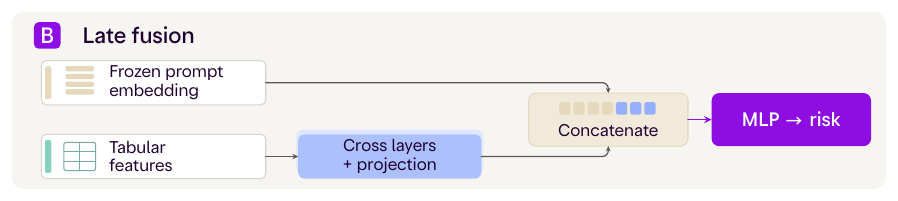}
  \end{subfigure}
  \caption{\textbf{NuFormer backbones and late fusion.} (A) NuFormer 2.0, 2.1 and 2.0 Mini hybrid backbones. (B) Late fusion of a frozen decoder embedding and tabular features.}
  \label{fig:model-architecture}
\end{figure}

NuFormer 2.0 and 2.1 use Gated DeltaNet (GDN) hybrid attention for faster training at long contexts and better predictive quality. They repeat a group of three GDN blocks~\citep{yang2025gated} followed by one causal softmax attention block, as in Qwen3-Next~\citep{qwen2025qwen3next}. NuFormer 2.0 Mini uses the same block pattern in a six-layer decoder (Figure~\ref{fig:model-backbones}). The decoder reads tokenized financial events followed by a task prompt. At fixed width, GDN's computation grows linearly with sequence length, while full attention grows quadratically. Both block types use RMSNorm, residual connections and SwiGLU feed-forward layers~\citep{zhang2019rmsnorm,shazeer2020glu}.

As context grows, our hybrid GDN model overtakes full attention, achieving approximately 13\% higher training throughput at 16K context (Appendix~\ref{app:hybrid-speed}).

In our comparisons, hybrid attention also reached higher validation AUC: at comparable training compute (Figure~\ref{fig:results-compute}) and in a single-run comparison at 4K context (Appendix Figure~\ref{fig:results-architecture}). Appendix~\ref{app:toy-architecture} reports a toy-task comparison. Olmo Hybrid's Theorem~1 (State-Based Recall Separation) provides a theoretical rationale: under its assumptions, recurrence and attention together solve state-based recall beyond either component alone~\citep{merrill2026olmohybrid}. Appendix~\ref{app:hybrid-theory} gives the assumptions.

\subsection{Model configurations}\label{sec:model-configurations}
Table~\ref{tab:decoder-configurations} compares the published 1.0 baseline with 2.0 (0.5B), 2.1 (2B), and 2.0 Mini (0.13B). The 2.0 Mini results reported here use 2.0 as the teacher.

\begin{table}[htbp]
  \centering
  \small
  \setlength{\tabcolsep}{2pt}
  \renewcommand{\arraystretch}{1.06}
  \begin{tabular*}{\linewidth}{@{\extracolsep{\fill}}lrrrr@{}}
    \toprule
    \addlinespace[2pt]
    & \shortstack[r]{\textbf{1.0}\\(0.33B)} & \shortstack[r]{\textbf{2.0}\\(0.5B)} & \shortstack[r]{\textbf{2.1}\\(2B)} & \shortstack[r]{\textbf{2.0 Mini}\\(0.13B)} \\
    \midrule
    Parameters (millions) & $\approx330$ & 508.4 & 1,886.7 & 133.8 \\
    GDN / full-attention blocks & 0 / 24 & 21 / 7 & 18 / 6 & 5 / 1 \\
    Hidden width & 1,024 & 1,024 & 2,048 & 1,024 \\
    Block normalization & LayerNorm & RMSNorm & RMSNorm$^{*}$ & RMSNorm \\
    Feed-forward type & GELU MLP & SwiGLU & SwiGLU & SwiGLU \\
    Feed-forward width & 4,096 & 3,072 & 6,144 & 1,728 \\
    Attention heads (query / key-value) & 16 / 16 & 16 / 8 & 8 / 2 & 8 / 4 \\
    Attention head width & 64 & 128 & 256 & 128 \\
    Attention Q/K normalization & None & RMSNorm & RMSNorm$^{*}$ & RMSNorm \\
    Attention output gate & None & None & Sigmoid & None \\
    GDN heads & -- & 12 & 16 & 12 \\
    GDN state per head (key $\times$ value) & -- & $64\times128$ & $128\times128$ & $64\times128$ \\
    Rotary dimensions per attention head & 0 & 0 & 64 & 0 \\
    Vocabulary size & 16,384 & 32,770 & 250,680 & 32,770 \\
    \bottomrule
  \end{tabular*}
  \caption{\textbf{Decoder configurations.} NuFormer 1.0's parameter count is approximate~\citep{braithwaite2026nuformer}; other totals include vocabulary weights. Mini uses attention in block four and GDN in the other five. Attention rows describe softmax blocks. $^{*}$Zero-centered RMSNorm. Appendix~\ref{app:decoder-components} gives projection and bias details.}
  \label{tab:decoder-configurations}
\end{table}
\FloatBarrier

\subsection{Task-conditioned prediction and late fusion}\label{sec:task-conditioned-prediction}\label{sec:late-fusion}\label{sec:regression-targets}
A learned task prompt specifies the outcome and prediction horizon. For classification tasks, the decoder converts the outcome logits at the task prompt into class probabilities. The hidden state at that same position can also serve as an embedding for a downstream model.

For numerical outcomes such as spending and balances, we use parallel-digit prediction. We represent each target as a sign and seven digits, with a fixed decimal scale per target. Each sign or digit is predicted at its own marker position after the task prompt. Softmax attention masks keep the markers from attending to one another, so the decoder predicts all eight tokens in parallel in one forward pass instead of decoding them one at a time. Training uses token cross-entropy on the sign and digits rather than a scalar regression loss, and target values never appear in the input. We reconstruct the numerical prediction by combining the sign and digit probabilities with their decimal place values (Appendix~\ref{app:numeric-readout}).

Late fusion combines cached decoder embeddings with application-specific tabular features in a small DCNv2 (Figure~\ref{fig:model-late-fusion}; \citealp{wang2021dcnv2}). In our adaptation experiments, training the fusion head alone on cached embeddings was roughly $10$--$20\times$ faster than jointly training the decoder adapters and fusion head (Appendix~\ref{app:numeric-readout}).

\section{Training and distillation}\label{sec:pretraining-adaptation}\label{sec:4}

\subsection{Training objectives}\label{sec:training-objectives}
We express the training objective for pretraining and fine-tuning as
\begin{equation}
\mathcal{L} = \alpha\mathcal{L}_{\mathrm{token}} + \beta\mathcal{L}_{\mathrm{task}}.
\label{eq:training-objective}
\end{equation}
We choose the nonnegative weights $\alpha$ and $\beta$ independently for each training stage. $\mathcal{L}_{\mathrm{token}}$ is full-vocabulary cross-entropy on supervised token targets. These include next-token targets in financial histories and, for numerical tasks, the sign and digit targets described in Section~\ref{sec:regression-targets}. $\mathcal{L}_{\mathrm{task}}$ is an additional task-specific loss. For example, the classification recipe uses token loss alone during pretraining and gives equal weight to token loss and binary cross-entropy during fine-tuning. Appendix~\ref{app:training-recipes} gives the loss weights and masking rules for binary and numeric targets.

\subsection{Financial pretraining}\label{sec:pretraining}
Pretraining context grew from 2K tokens in NuFormer 1.0 to 4K in 1.1 and 2.0. NuFormer 2.1 extends this window to 8K, initializing from pretrained Bonsai 2B weights~\citep{prism2026bonsai} rather than from scratch. Initialization comparisons appear in Section~\ref{sec:open-weight-models}.

Pretraining uses Muon for internal weight matrices and AdamW for the remaining parameters, including embeddings and normalization scales~\citep{jordan2024muon,loshchilov2019adamw}. We batch Muon updates during pretraining (Section~\ref{sec:training-throughput}). Section~\ref{sec:training-cp} describes how we compute Muon updates when weight matrices are sharded across GPUs. After linear warmup, the learning rate stays constant, allowing training to continue without changing the schedule~\citep{yano2026wso}. Table~\ref{tab:training-schedules} summarizes the training settings; Appendix~\ref{app:training-recipes} gives run-specific settings.

\begin{table}[htbp]
  \centering
  \small
  \setlength{\tabcolsep}{3pt}
  \renewcommand{\arraystretch}{1.12}
  \begin{tabularx}{\linewidth}{@{}lXX@{}}
    \toprule
    Setting & Financial pretraining & Task fine-tuning \\
    \midrule
    Context limit (tokens) & 8K & 32K \\
    Batch (rows per update) & 1,024 & 256 \\
    Optimizer & Muon and AdamW & AdamW \\
    Base learning rate & \(3\times10^{-4}\) & \(3\times10^{-6}\) \\
    After linear warmup & Constant rate & Cosine decay to 1\% of peak \\
    \bottomrule
  \end{tabularx}
  \caption{\textbf{NuFormer 2.1 training settings.}}
  \label{tab:training-schedules}
\end{table}
\FloatBarrier

\subsection{Fine-tuning and late fusion}\label{sec:task-fine-tuning}\label{sec:downstream-adaptation}
With the settings in Table~\ref{tab:training-schedules}, fine-tuning starts from the final financial pretraining checkpoint, updates all decoder weights at 32K context, and selects the checkpoint by validation ROC AUC. A shared checkpoint can support multiple tasks, while adaptation to a new product or market produces a separate checkpoint (Section~\ref{sec:predictive-performance}).

For late fusion, we freeze the decoder and use target labels to train a small DCNv2 on cached decoder embeddings and application-specific tabular features (Figure~\ref{fig:model-late-fusion}). When the tabular features change, we reuse the embeddings and retrain only the fusion network. In our adaptation experiments, retraining the fusion head on cached embeddings was substantially faster than jointly training the decoder adapters and fusion head (Section~\ref{sec:late-fusion}).

\subsection{Student selection and distillation}
\label{sec:10-distillation}

\begin{figure}[!htbp]
    \centering
    \includegraphics{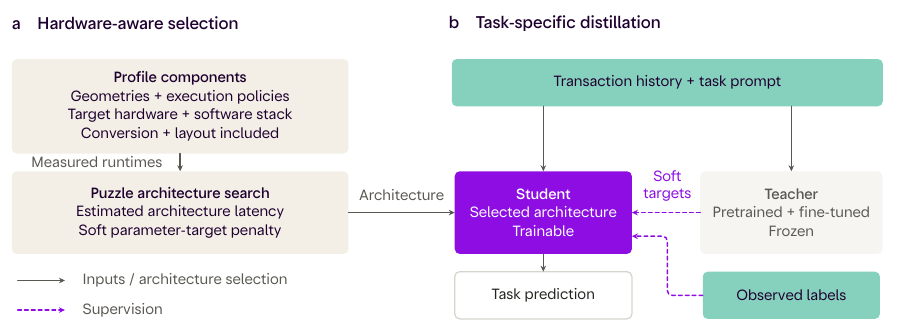}
    \caption{Hardware-aware student selection and task-specific distillation~\citep{smallcreditmodels}. \textbf{(a)} Measured component runtimes guide a Puzzle-based search over estimated architecture latency with a soft parameter-target penalty. \textbf{(b)} A frozen teacher and observed labels supervise the selected student. Solid arrows show inputs, outputs or architecture selection; dashed arrows show supervision rather than teacher-weight transfer.}
    \label{fig:minification-method}
\end{figure}

After pretraining and fine-tuning, NuFormer models are deployed in production, where they can serve more than 100 million users each day. We therefore combine hardware-aware student architecture selection with task-specific distillation to produce smaller models while limiting the loss of predictive quality (Figure~\ref{fig:minification-method}).

The student architecture search is based on Puzzle~\citep{bercovich2025puzzle}, which employs mixed-integer optimization to select model architectures under hardware constraints. This method was adapted to NuFormer's hybrid architecture, utilizing measured component runtimes to guide the search~\citep{smallcreditmodels}. Executable components were profiled across candidate geometries and supported execution policies on the target hardware (B200/B300s) and software stack. These measurements included conversion and layout operations to capture shape-dependent kernel performance and execution overhead. Appendix~\ref{sec:formulation} gives the search objective and constraints.

Once architectures are selected, we train each student to match the frozen teacher’s predictions while also learning from observed labels~\citep{smallcreditmodels}. Under action-token-only distillation, teacher supervision is restricted to the positions where the model predicts the default or non-default token. The teacher’s probabilities provide a graded target alongside the binary observed outcome, focusing distillation on the prediction task. Our controlled ablation compares this formulation with distillation across the full sequence, keeping observed-label supervision fixed. Appendix~\ref{app:controlled-distillation} gives the objectives and training details.

Replacing the sequence model changes the embeddings used by the late-fusion network. For credit-card prediction, we also distill this network using Mini's embeddings and tabular features as inputs, and observed labels and teacher fusion scores as targets~\citep{smallcreditmodels}. Appendix~\ref{sec:deployment-configuration} describes the full deployment setup.
\FloatBarrier

\section{Training infrastructure}\label{sec:6}

Training larger models on longer customer histories required changes across the training stack. The largest NuFormer 1.0 model used distributed data parallelism (DDP) to train 330 million parameters with a 2K-token context window \citep{braithwaite2026nuformer}.

NuFormer 2.1 has 2B parameters and uses a vocabulary of about 250K tokens (Table~\ref{tab:decoder-configurations}). Fine-tuning uses a 32K-token context window (Section~\ref{sec:pretraining-adaptation}). With DDP, only one sample fits on each GPU. To make training at this scale practical, we designed the new framework around three goals:
\begin{itemize}
  \item \textbf{Capability.} Fit longer histories by distributing model state and activations across GPUs.
  \item \textbf{Efficiency.} Increase the number of tokens each GPU processes per second.
  \item \textbf{Craftsmanship.} Keep sharding inside the framework so existing task heads and metrics can use the same interface.
\end{itemize}

\subsection{Fully sharded data parallelism (FSDP) and context parallelism (CP)}\label{sec:training-cp}

To fit a 2B model at 32K tokens, we added three-dimensional parallelism to the framework. DDP replicates weights, gradients and optimizer state on every GPU. FSDP2, the second version of PyTorch's FSDP, shards that state across GPUs \citep{zhao2023fsdp,pytorch2026fsdp2}, and context parallelism splits each history across a small group of GPUs, so no single device holds a whole history's activations \citep{liu2023ringattention}. Our device mesh combines replicas, shards and context groups. Making these forms of parallelism work together required changes to attention, loss computation and optimizer updates.

\begin{figure}[!t]
  \centering
  \includegraphics{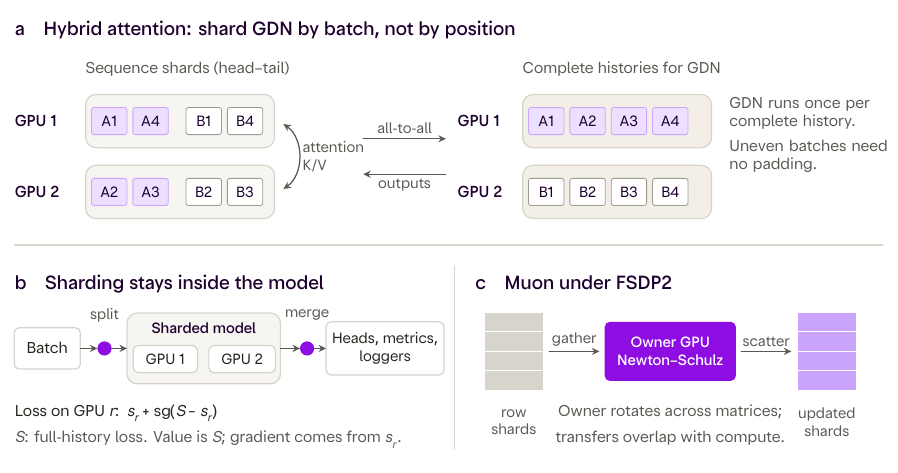}
  \caption{\textbf{Context parallelism in the NuFormer framework.} (a) Attention runs on head--tail sequence shards, while GDN receives complete histories through an all-to-all. (b) Boundary hooks keep sharding inside the model, and the stop-gradient loss reports full-history values with local gradients. (c) Sharded Muon orthogonalizes each matrix's update on a rotating owner GPU. Sizes are illustrative.}
  \label{fig:training-parallelism}
\end{figure}

\paragraph{Hybrid attention.} PyTorch provides context parallelism for full attention, including a head--tail layout that pairs an early and a late chunk on each GPU to balance causal attention work. GDN needs a different approach: its recurrence and short convolution must read a history in order (Section~\ref{sec:architecture}). To keep the head--tail layout, rather than use the contiguous-layout context-parallel kernels in Flash Linear Attention \citep{flashlinearattention}, we shard GDN by batch instead of by position: an all-to-all exchange gives each GPU in a context group complete histories for its share of the batch, runs GDN on them once, and returns every output chunk to the GPU that holds it (Figure~\ref{fig:training-parallelism}). Compared with recomputing GDN for the whole batch on every GPU, this raises end-to-end throughput by about 12\% on two GPUs.

\paragraph{Simple logging and metrics under sharding.} Distributing a history across GPUs should preserve the training interface researchers already use. Task heads, metrics, loggers, schedulers and checkpoint policies should not need to track which positions each GPU holds. We contain sharding at the model boundary instead: one hook splits each batch into per-GPU pieces as it enters the model, and another reassembles the outputs that the rest of the training stack reads. Code inside the boundary works on local pieces, while code outside it sees the same tensors as in unsharded training.

The loss must remain consistent when a history is split across GPUs. Its value should cover the whole history, so that averages and logged losses match unsharded training, but each GPU should backpropagate only the loss at its own positions, or FSDP would add duplicate gradient contributions. Each GPU $r$ therefore returns
\[
  s_r + \mathrm{sg}(S - s_r),
\]
where $s_r$ is the loss summed over the positions it holds, $S$ is the sum of these losses over its context group, and $\mathrm{sg}$ stops the gradient. Every GPU reports the full-history loss, while its gradient comes from $s_r$ alone. FSDP then combines these complementary gradients with a divisor that excludes context peers, so they never count as extra examples.

\paragraph{Muon under FSDP2.} Muon orthogonalizes the update for each weight matrix as a whole \citep{jordan2024muon}, but FSDP2 stores only a slice of each matrix on each GPU, and orthogonalizing the slices separately would compute a different update. Distributed Muon solves this by gathering the full update for each matrix on every GPU, which repeats the orthogonalization everywhere \citep{liu2025muonscalable}. Following the rank-conditional scheme described by \citet{mainhorse2025parallelizingmuon}, our sharded Muon instead gathers each matrix's update onto a single GPU, orthogonalizes it there and returns the pieces. Ownership rotates across GPUs, so each GPU orthogonalizes only its share of the updates, and transfers overlap with computation.

Together, these changes let us train the 2B model on 32K-token histories using half the GPUs required by DDP. We also adapted data loading, checkpointing and parameter synchronization for distributed runs. DDP pretraining checkpoints load directly into FSDP2 fine-tuning.

\subsection{Throughput and memory efficiency}\label{sec:training-throughput}

\begin{figure}[!t]
  \centering
  \includegraphics{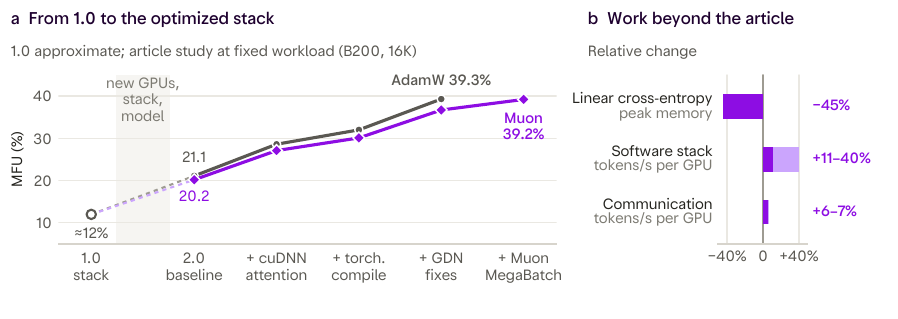}
  \caption{\textbf{Squeezing more out of every GPU.} (a) MFU rose from about 12\% on the NuFormer 1.0 stack \citep[within the 10--15\% range in][]{yoshida2026benchmarking} to about 39\%. The first step combines new GPUs and software with a larger model and longer context. Later steps show optimizations on a fixed B200 workload at 16K tokens \citep{patnia2026mfu}. (b) Peak-memory savings and throughput gains from separate experiments; these percentages should not be added together. For ranges, dark bars reach the lower reported value and lighter extensions reach the upper value.}
  \label{fig:training-mfu}
\end{figure}

Making larger models fit was the first step. We then focused on faster training steps and lower peak memory, allowing larger per-GPU batches to make better use of available compute. Our earlier article \citep{patnia2026mfu} describes the kernel, compiler and optimizer improvements in detail: selecting cuDNN's attention kernels, compiling the training step, repackaging the GDN kernels for the compiler and batching Muon's updates raised MFU from about 20\% to about 39\% in a controlled setting (Figure~\ref{fig:training-mfu}). In a separate benchmark of a 1.7B-parameter model at 16K context, the optimized stack delivers about $2.7\times$ the throughput of the 1.0 training stack. Beyond the article, three further changes cut peak memory and raised throughput.

\paragraph{Linear cross-entropy with QuACK.} NuFormer 2.1's 250K-token vocabulary places substantial demand on memory: a single 32K-token history would produce about 16\,GB of bfloat16 (BF16) logits. We fuse the output projection with the loss using the linear cross-entropy kernels in QuACK \citep{daoailab2026quack}. The forward pass projects one chunk of tokens at a time into a reusable buffer and computes that chunk's loss and gradients before moving on, so neither the full logits tensor nor its gradient is ever stored. Together with a fix to the loss computation, these kernels cut peak memory by 45\% with a 250K vocabulary at 16K tokens.

\paragraph{A newer software stack.} Upgrading PyTorch and CUDA on B300 GPUs enabled native cuDNN attention for the 256-wide attention heads in NuFormer 2.1, adding 11--40\% more tokens per second per GPU, most at longer contexts.

\paragraph{Communication best practices.} Sharding adds communication to every step. We reduce this overhead by sending Muon updates in BF16, matching the precision of its Newton--Schulz computation. With gradient accumulation, we can also defer the all-reduce across replicas to the last micro-batch of each step. In a four-node run, these refinements raised throughput by 6--7\%.

\FloatBarrier

\clearpage
\section{Experiments and results}\label{sec:8}

\subsection{Main results}\label{sec:predictive-performance}

\begin{figure}[!htbp]
  \centering
  \includegraphics{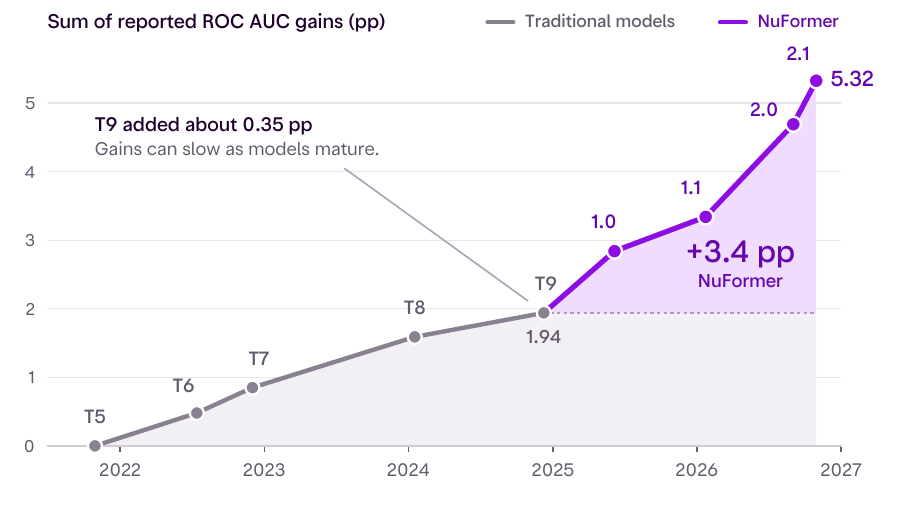}
  \caption{\textbf{Cumulative ROC AUC gains for Brazilian credit cards.} We set cumulative gain to zero at T5, the model approved in October 2021. Each subsequent point adds one reported gain. The purple shading shows the four NuFormer gains (Table~\ref{tab:country-foundation-baselines}) above the sum of the T6--T9 estimates. We do not extrapolate the gray line because gains can slow as traditional models mature.}
  \label{fig:historical-gains}
\end{figure}

\textbf{Brazilian credit risk.} Figure~\ref{fig:historical-gains} traces cumulative gains in ROC AUC for Brazilian credit cards. T9 improved on T8 by an estimated 0.35 percentage points (pp). By then, our traditional models may have been approaching saturation, making each additional point harder to achieve. Each NuFormer generation gained at least 0.5~pp, our benchmark for a strong year of improvement. The four gains sum to 3.4~pp (Figure~\ref{fig:intro-results}).

\textbf{Across products and markets.} Our experiments with NuFormer 1.0 showed gains in Brazilian credit-risk prediction. NuFormer 2.0 shows gains in risk prediction for personal and business credit cards and loans in Brazil. NuFormer models also show gains for credit cards in Mexico and Colombia.

\textbf{Transfer across markets and products.} In our cross-market experiments, we initialized destination models using Brazil-trained weights and continued training exclusively on local data. For Colombian credit cards, starting from a Brazil-trained model improved validation AUC over training from scratch. A personal-loan model trained in Brazil improved personal-loan risk prediction in Mexico. Within Brazil, adapting a credit-card model improved loan predictions (Table~\ref{tab:country-foundation-baselines}).

\begin{table}[p]
\centering
\begingroup
\setlength{\parindent}{0pt}
\setlength{\parskip}{0pt}
{\raggedright\fontsize{17}{21}\selectfont\bfseries Predictive gains across markets and products\par}
\vspace{1.3mm}
\definecolor{gainInk}{HTML}{230A37}
\definecolor{gainPaper}{HTML}{FBF5FF}
\definecolor{gainWarm}{HTML}{BB8AE0}
\definecolor{gainTick}{HTML}{79409B}
\definecolor{gainBerry}{HTML}{52217B}
\newcommand{\gainBand}[1]{%
  \begingroup
  \pgfmathsetmacro{\gainTint}{min(100,100*#1/4.5)}%
  \colorlet{gainSurface}{gainWarm!\gainTint!gainPaper}%
  \begin{tikzpicture}[x=5.2mm,y=1mm,baseline=-.90mm]
    \path[use as bounding box] (-.21,-2.10) rectangle (6.33,2.10);
    \fill[gainSurface] (-.21,-2.10) rectangle (6.33,2.10);
    \draw[gainTick!27!gainSurface,line width=.35pt] (0,0) -- (4.5,0);
    \draw[gainTick,line width=.50pt] (.5,-1.42) -- (.5,1.42);
    \draw[gainBerry,line width=1.50pt] (0,0) -- (#1,0);
    \node[anchor=base east,text=gainInk,inner sep=0pt,outer sep=0pt,
      font=\tabularnums\bfseries\fontsize{9.6}{10}\selectfont] at (6.13,-1.13)
      {+#1\ifstrequal{#1}{3.0}{\phantom{0}}{}};
  \end{tikzpicture}%
  \endgroup}
\newcommand{\resultrow}[4]{#1 & #2 & #3 & \gainBand{#4}\\}
\newcommand{\market}[1]{%
  \noalign{\vskip 1.7mm}
  \multicolumn{4}{@{}l@{}}{\bfseries\fontsize{12.3}{14}\selectfont\color{gainBerry}#1}\\[.25mm]
  \noalign{{\color{gainWarm!65!white}\hrule height .45pt}\vskip .45mm}}
\newcommand{\product}[1]{\multicolumn{4}{@{}l@{}}{\bfseries #1}\\[.35mm]}
\newcommand{\coltitle}[1]{{\fontsize{10.4}{12.2}\selectfont\bfseries\color{gainBerry}#1}}
\setlength{\tabcolsep}{0pt}
\renewcommand{\arraystretch}{1.24}
\fontsize{9.2}{11}\selectfont
\begin{tabular*}{\linewidth}{@{}>{\raggedright\arraybackslash}p{36mm}@{\extracolsep{\fill}}>{\raggedright\arraybackslash}p{35mm}>{\raggedright\arraybackslash}p{39mm}r@{}}
\multicolumn{1}{@{}l}{\coltitle{Model or product}} & \multicolumn{1}{@{}l}{\coltitle{Baseline}} & \multicolumn{1}{@{}l}{\coltitle{Prediction horizon}} & \coltitle{ROC AUC gain (pp)}\\
\market{Brazil}
\product{Personal credit cards}
\resultrow{NuFormer 1.0}{Pre-foundation model}{Long term}{0.90}
\resultrow{NuFormer 1.1}{NuFormer 1.0}{Long term}{0.50}
\resultrow{NuFormer 2.0}{NuFormer 1.1}{Long term}{1.35}
\resultrow{NuFormer 2.1}{NuFormer 2.0}{Long term}{0.63}
\noalign{\vskip 1.8mm}
\product{Adding NuFormer features to Brazilian risk models}
\resultrow{Personal credit card}{\multirow[t]{8}{=}{Each product's tabular predictor alone}}{Medium term}{0.65}
\resultrow{}{}{Long term}{0.85}
\resultrow{Reactivated personal credit card}{}{Medium term}{4.36}
\resultrow{Business credit card}{}{Long term}{1.24}
\resultrow{Personal loan}{}{Short term}{3.78}
\resultrow{}{}{Long term}{3.63}
\resultrow{Business loan}{}{Short term}{2.89}
\resultrow{}{}{Medium term}{2.80}
\market{Mexico}
\product{NuFormer for credit cards}
\resultrow{Credit-limit review subgroup}{\multirow[t]{2}{=}{Local tabular model}}{Long term}{1.52}
\resultrow{Increase-eligible accounts}{}{Long term}{1.58}
\market{Colombia}
\product{NuFormer for credit cards}
\resultrow{Credit-limit review subgroup}{Preceding production tabular model}{Long term}{1.03}
\market{Transfer}
\product{Across markets and products}
\resultrow{Brazil → Colombia, credit cards}{Random initialization}{Long term}{0.46}
\resultrow{Brazil → Mexico, personal loans}{Local tabular loan model}{Medium term}{3.0}
\resultrow{Brazil, cards → loans}{Production personal-loan model}{Long term}{0.57}
\end{tabular*}\par
\captionsetup{position=bottom,justification=raggedright,singlelinecheck=false,skip=2.4mm}
\caption[Predictive gains across markets and products]{\textbf{NuFormer improves credit-risk prediction in Brazil, Mexico, and Colombia.} For calendar-based targets, short, medium, and long term correspond to horizons of roughly one, three to four, and six months. The vertical tick marks +0.50, our reference for a strong year of improvement.}
\label{tab:country-foundation-baselines}
\endgroup
\par\medskip
{\raggedright\normalsize From business loans in Brazil to credit cards in Colombia and Mexico, NuFormer improved on every baseline in Table~\ref{tab:country-foundation-baselines}.\par}
\end{table}

\clearpage

\begingroup
\setlength{\intextsep}{6pt plus 2pt minus 1pt}
\subsection{Ablations}\label{sec:results-ablations}

\subsubsection{Model size and training data}
We wanted to understand how the amount of training data and model size affect NuFormer's performance on the Brazilian credit-card default task. We trained models ranging from 0.8B to 9B parameters at two token budgets. For the two smaller models, we also tested whether starting from open-source weights improved AUC after fine-tuning\footnote{Model cards for the \href{https://huggingface.co/Qwen/Qwen3.5-0.8B}{0.8B} and \href{https://huggingface.co/Qwen/Qwen3.5-2B}{2B} checkpoints.} (Figure~\ref{fig:results-scale}b). At every model size, increasing the training budget from about 400 million to 4 billion tokens improved validation AUC by 2.09 to 2.44 percentage points (Figure~\ref{fig:results-scale}a).

\begin{figure}[H]
\centering
\includegraphics{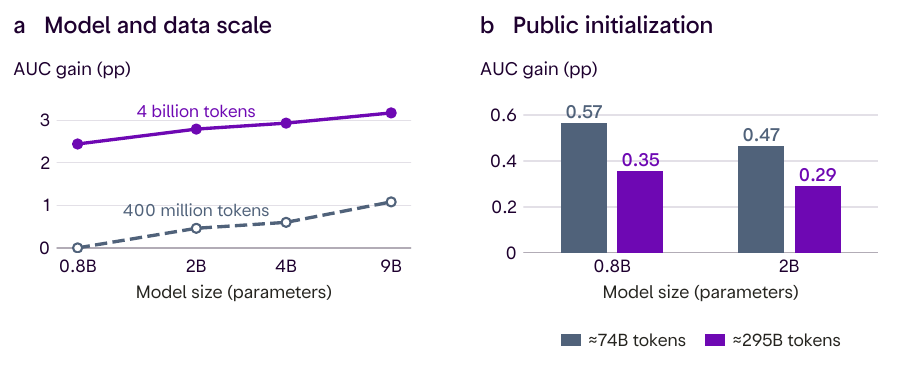}
\caption{\textbf{Model scale and initialization for Brazilian credit-card default prediction.} (a) Validation AUC gain by model size and training data. (b) Test AUC gain after fine-tuning, comparing pretrained and random initialization at the same token budget.}
\label{fig:results-scale}
\end{figure}

\textbf{In the full-scale NuFormer 2.0 and 2.1 runs, we see no clear sign of saturation (Figure~\ref{fig:nuformer-2-pretraining} shows the 2.0 run). As pretraining continues, validation AUC trends upward and validation loss continues to fall.}

\begin{figure}[H]
\centering
\includegraphics{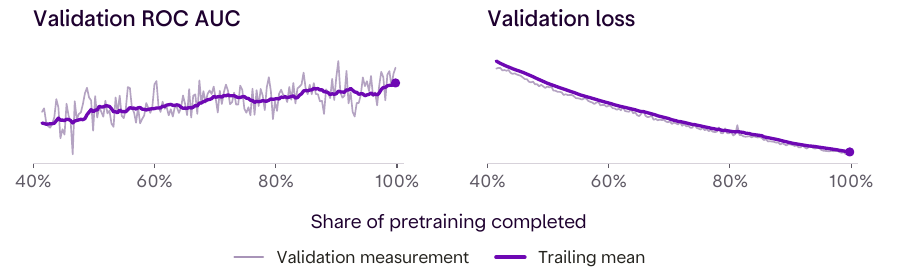}
\caption{NuFormer 2.0 was pretrained on roughly 2.5 trillion tokens. The figure zooms in on the final 60\% of pretraining. Validation AUC trended upward and validation loss continued to fall, with no clear plateau by the end of the run. Each series is scaled to its own range; absolute values are omitted.}
\label{fig:nuformer-2-pretraining}
\end{figure}

\Needspace{9\baselineskip}
\subsubsection{Adapting open-weight models}\label{sec:open-weight-models}
To choose how to initialize NuFormer 2.1, we pretrained its 2B architecture once from scratch and once using weights from a compatible open-source model~\citep{prism2026bonsai}. Both runs used a budget of about 40 billion tokens. Before fine-tuning, starting from the open-source weights improved ROC AUC by 0.55 percentage points on validation and 0.96 points on the test set (Figure~\ref{fig:bonsai-init}).
\begin{figure}[H]
\centering
\includegraphics{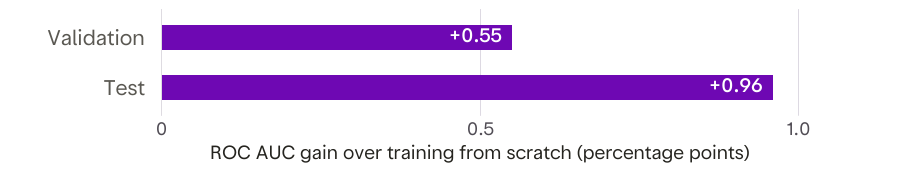}
\caption{\textbf{Initialization of the NuFormer 2.1 architecture.} Gains are measured at the end of financial pretraining, before fine-tuning. Both runs used the same training recipe and a 4K context window.}
\label{fig:bonsai-init}
\end{figure}

\subsubsection{Sequence architecture and training compute}\label{sec:architecture-results}
At 16K tokens, the Gated DeltaNet hybrid pulled ahead of full attention, delivering at least 13\% higher training throughput (Appendix~\ref{app:hybrid-speed}). Across more than 300 Brazilian credit-risk experiments, the best hybrid models also achieved higher validation AUC at comparable compute budgets. \textbf{The hybrid trained faster at long context and used about 82\% fewer estimated training FLOPs to match full attention at the same validation AUC (Figure~\ref{fig:results-compute}).}
\begin{figure}[H]
\centering
\includegraphics{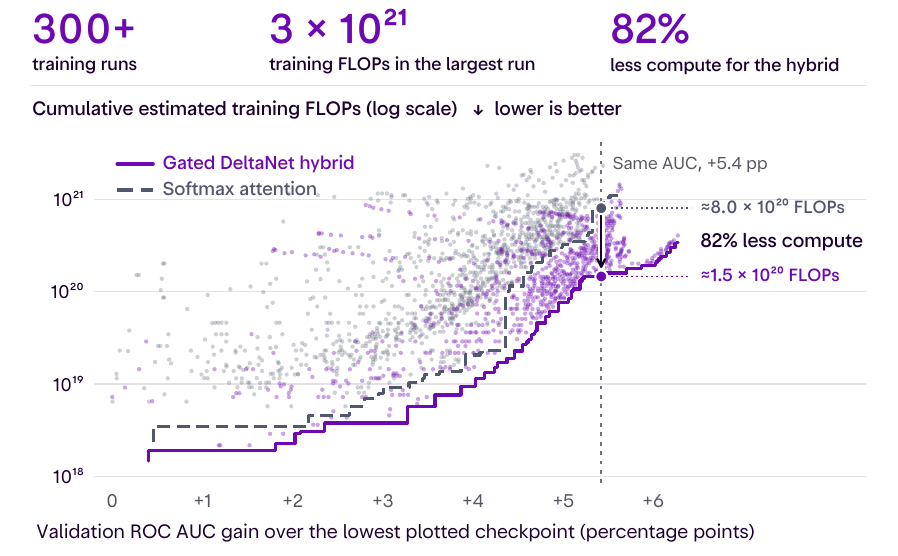}
\caption{\textbf{Training compute at matched validation AUC.} Points show validation checkpoints. Lines trace the best AUC reached at each compute budget. The arrow compares the two curves at the same AUC.}
\label{fig:results-compute}
\end{figure}

\FloatBarrier

\Needspace{9\baselineskip}
\subsubsection{Joint classification and regression}\label{sec:9}
\textbf{We tested whether adding regression tasks could improve classification performance and how both types of prediction scale with training data.} NuFormer 2.1 supports 15 classification targets and 25 regression targets. On a research benchmark with 28-layer full-attention decoders at a 4K context, we compared classification-only training with joint classification and regression. The joint model had slightly higher mean AUC in both classification groups at all three training budgets (Figure~\ref{fig:multitask-forty-scaling}). Regression performance also improved with more training data.

\begin{figure}[H]
  \centering
  \includegraphics{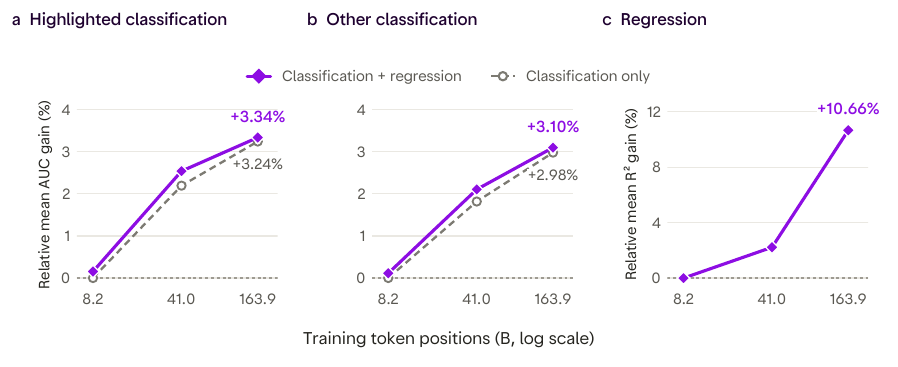}
  \caption{\textbf{Joint classification and regression at research scale.} Panels (a,b) compare classification-only and joint training on highlighted and other classification targets; panel (c) shows regression performance. Gains are relative changes in unweighted group means. Panels (a,b) use the classification-only model at 8.2B token positions as the AUC reference and (c) uses the joint model at 8.2B as the $R^2$ reference, with probability-weighted numerical decoding. Two classification targets use scores from related trained targets.}
  \label{fig:multitask-forty-scaling}
\end{figure}
\FloatBarrier

\endgroup
\subsection{Quality and throughput of distilled students}\label{sec:10}

We use the NuFormer 2.0 model for Brazilian credit-card default risk as the teacher and compare the students' predictive quality and inference throughput~\citep{smallcreditmodels}. The architecture search described in Section~\ref{sec:10-distillation} yielded four student tiers with nominal parameter budgets of 0.5B (Turbo), 0.13B (Mini), 14.3M (Extra Mini) and 3M (Nano) (Table~\ref{tab:candidate-architectures}). Appendix~\ref{app:task-specific-distillation} reports the controlled distillation ablation, while Section~\ref{sec:11} evaluates the deployed models.

We screened candidate architectures after 20\% of one training epoch over 143.6M examples. In preliminary experiments, candidate rankings generally stabilized by this point, so only the selected students completed the epoch. The deployed Mini in Section~\ref{sec:11} was trained separately on more data (Appendix~\ref{sec:deployment-configuration}).

\begin{figure}[!htbp]
    \centering
    \includegraphics{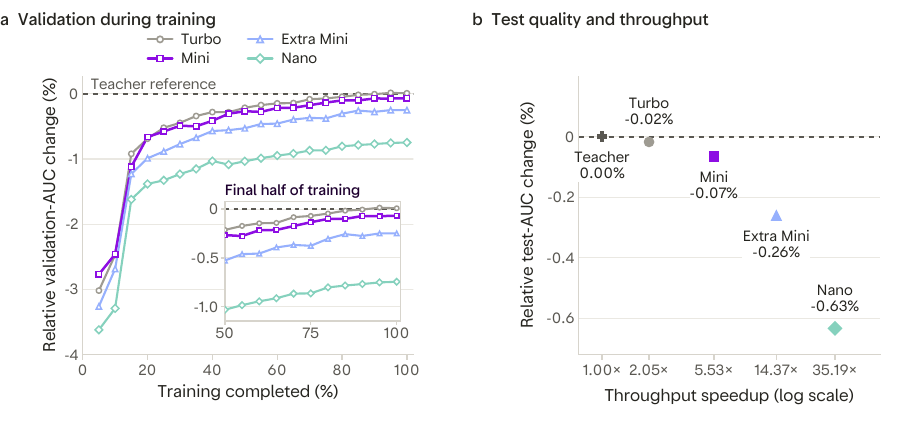}
    \caption{Distilled students on the Brazilian credit-card task (143.6M training examples)~\citep{smallcreditmodels}. \textbf{(a)} Validation ROC AUC during training for the four selected students, relative to the teacher's fixed best-validation checkpoint. \textbf{(b)} Final test-AUC change and inference-throughput speedup relative to the teacher. AUC changes are relative percentages, $100(\mathrm{AUC}_{\mathrm{student}}/\mathrm{AUC}_{\mathrm{teacher}}-1)$, and throughput uses a logarithmic axis.}
    \label{fig:final-suite-test-throughput}
\end{figure}

Turbo and Mini finished training closest to the teacher in validation AUC, followed by Extra Mini and Nano (Figure~\ref{fig:final-suite-test-throughput}a). In the internal benchmark (Figure~\ref{fig:final-suite-test-throughput}b), Mini achieved $5.53\times$ the teacher's throughput with a relative test-AUC reduction of $0.07\%$, whereas Nano reached $35.19\times$ throughput with a $0.63\%$ reduction. In the production sequence-inference pipeline, which uses length bucketing and bucket-specific batch sizes, Mini achieved approximately $4.4\times$ the teacher's throughput (Section~\ref{sec:11}).

\section{Application evaluation and operating behavior}\label{sec:11}\label{sec:deployment}

We deployed task-specialized students for credit-card default prediction, personal loans and multitask credit-risk scoring. Under their respective serving configurations, the students achieved approximately $4.4\times$ their teachers' sequence-inference throughput~\citep{smallcreditmodels}. We examine the credit-card deployment in detail below.

\textbf{Out-of-time quality.} For the credit-card deployment, we evaluated the long-term default target on 7.65 million held-out credit decisions made after training ended~\citep{smallcreditmodels}. Across these decisions, the deployed Mini late-fusion system's ROC AUC was 0.03\% lower than the teacher late-fusion system's. For the sequence model alone, Mini's ROC AUC was 0.05\% lower than its teacher's. We express relative ROC AUC differences as $100(\mathrm{AUC}_{\mathrm{model}}/\mathrm{AUC}_{\mathrm{reference}}-1)$, in percent.

\begin{figure}[!htbp]
    \centering
    \includegraphics{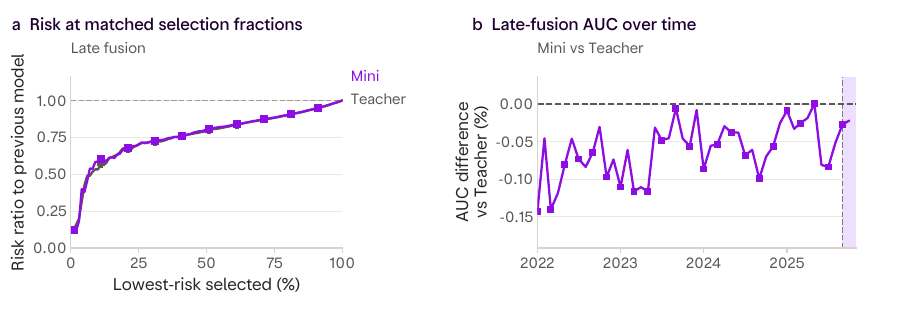}
    \caption{Credit-card late-fusion deployment evaluation~\citep{smallcreditmodels}. \textbf{(a)} Cumulative long-term default risk relative to previous production at matched fractions of lowest-risk observations in the out-of-sample, out-of-time population. \textbf{(b)} Relative ROC AUC difference (\%) between Mini and teacher late-fusion systems over time using a historical sample of 10M observations. The dashed vertical line marks the end of training. Results are point estimates; comparisons are retrospective.}
    \label{fig:compression-deployment}
    \label{fig:production-risk-curves}
    \label{fig:production-monthly-auc}
\end{figure}

\textbf{Ranking and stability.} Each model ranked the same credit decisions by predicted default risk. We selected the same fraction of lowest-risk decisions from each ranking and compared their observed long-term default risk (Figure~\ref{fig:compression-deployment}a)~\citep{smallcreditmodels}. At the 50\% cutoff, the group selected by Mini had 19.5\% lower risk than the group selected by the previous production model. For the teacher late-fusion system, the reduction was 20.3\%. This retrospective comparison describes ranking behavior and cannot establish the effect of a credit-policy change.

We tracked the relative ROC AUC gap between Mini and its teacher over time for the long-term default target on a historical sample of 10M observations. Figure~\ref{fig:compression-deployment}b shows the late-fusion comparison; Appendix~\ref{sec:extended-production-eval} (Figure~\ref{fig:production-deployment-supplement}b) gives the sequence-model comparison. Mini's relative AUC gap to the corresponding teacher varied over time, with no pronounced widening during the held-out period. During that period, the gap was smaller for the late-fusion system than for the sequence model alone.

\Needspace{3\baselineskip}
\textbf{Throughput and cost.} For production sequence inference, we measured approximately 928 rows per second for Mini versus 211 for the teacher, or $4.4\times$ the throughput~\citep{smallcreditmodels}. We used length buckets with a batch size selected for each bucket. If GPU allocation and hourly prices are equal, the observed $4.4\times$ throughput ratio implies approximately 77\% less GPU time per scored row and a corresponding reduction in sequence-inference GPU cost per row.

\textbf{Deployment.} We deployed Mini and its distilled late-fusion network across the full credit-card serving population~\citep{smallcreditmodels}. We stopped at distillation because the application could tolerate little further loss in predictive quality. Appendix~\ref{sec:extended-production-eval} gives the deployment configuration, probability-quality and risk-band diagnostics, the account-population comparison and inference job timings.

\FloatBarrier
\section{Conclusion}\label{sec:13}\label{sec:12}

We present NuFormer 2.0, a family of foundation models that learns from customers' financial histories and supports 40 prediction tasks, from default risk to spending and balances. Our models have had a strong impact on credit-risk prediction in Brazil, Colombia, and Mexico, improving on local baselines in all three markets. We also demonstrate transfer within and across geographies, adapting a Brazilian credit-card model to personal loans in Brazil and adapting Brazil-trained models to credit-card risk in Colombia and personal-loan risk in Mexico.

NuFormer 2.0's architecture improved predictive accuracy and trained faster at longer context lengths in our experiments. The new training stack delivered several times the throughput of the 1.0 stack in our benchmark. With much more financial data still to bring into training, our results so far suggest that foundation models are the right direction for financial prediction.

\Needspace{13\baselineskip}
\pdfbookmark[0]{Privacy and data use}{privacy-data-use}
\subsection*{Privacy and data use}
NuFormer is developed for defined financial prediction tasks. Personal data used in its development and application are processed subject to applicable privacy laws, documented purposes and legal bases, and appropriate data-minimization, access, retention, security, and model-governance controls. In the cross-market experiments described in this paper, only model weights were transferred to initialize destination-market models; customer-level records were not transferred between countries. Destination-market models were trained, evaluated, and calibrated using local data. These safeguards do not replace applicable transparency obligations or individuals’ rights, including rights relating to automated decisions.

\setlength{\bibsep}{3.5pt minus 1.5pt}
\renewcommand\bibsection{%
  \Needspace{9\baselineskip}%
  \pdfbookmark[0]{\refname}{references-bookmark}%
  \section*{\refname}}
\begingroup
\makeatletter
\g@addto@macro\UrlBreaks{\do\-}
\makeatother

\endgroup

\appendix
\pdfbookmark[0]{Appendices}{appendices-bookmark}

\section{Architecture and training details}\label{app:b}

\subsection{Training throughput across context lengths}\label{app:hybrid-speed}
We conducted a training throughput benchmark on eight B300 GPUs at context lengths of 4K, 8K and 16K tokens. Both decoders had 0.5B parameters and 28 blocks. We compared the hybrid from Section~\ref{sec:model-configurations} with a full-attention baseline using RoPE. From 4K to 16K, throughput fell by 12\% for the hybrid and 32\% for full attention. Full attention was faster at 4K and 8K, but the hybrid was 13\% faster at 16K (Table~\ref{tab:hybrid-context-throughput}).

\begin{table}[htbp]
  \centering
  \small
  \begin{tabular}{@{}lrrr@{}}
    \toprule
    Context & Full attention & GDN hybrid & Hybrid / full attention \\
    \midrule
    4K  & 1,006K & 877K & $0.87\times$ \\
    8K  & 874K & 836K & $0.96\times$ \\
    16K & 683K & 773K & $1.13\times$ \\
    \bottomrule
  \end{tabular}
  \caption{\textbf{Training throughput by context length.} Rates count all token slots processed per second across the eight GPUs, including padding.}
  \label{tab:hybrid-context-throughput}
\end{table}

\subsection{Controlled toy tasks}\label{app:toy-architecture}
We conducted a study to test whether a GDN block helps a decoder track values as they change. Both decoders had two blocks. The baseline used full attention in both, and the hybrid replaced the first with a simplified GDN block. The hybrid scored higher on four of five seeds for each recall task and on all five for risk prediction (Table~\ref{tab:toy-hybrid-results}).

\begin{table}[htbp]
  \centering
  \small
  \setlength{\tabcolsep}{4pt}
  \renewcommand{\arraystretch}{1.13}
  \begin{tabularx}{\linewidth}{@{}l*{3}{>{\raggedright\arraybackslash}X}@{}}
    \toprule
    & \textbf{Interleaved recall} & \textbf{Delayed recall} & \textbf{Risk prediction} \\
    \midrule
    Task & Answer 12 queries about six keys as their values are overwritten. & Answer 12 shuffled queries about the final values after all six overwrites. & Predict a binary outcome sampled from the final values of eight features after eight revisions. \\
    Updates / batch size & 100 / 64 & 100 / 64 & 200 / 128 \\
    Held out per seed & 512 episodes & 512 episodes & 2,048 examples \\
    \midrule
    Decoder settings & \multicolumn{3}{l@{}}{Width 32, four heads, pre-RMSNorm, GELU and learned positions.} \\
    Model size & \multicolumn{3}{l@{}}{About 18K parameters per model, matched to within four parameters.} \\
    Training & \multicolumn{3}{l@{}}{CPU, AdamW, learning rate 0.003, weight decay 0.01, gradient clip 1.} \\
    \midrule
    Metric & All 12 correct (\%) & All 12 correct (\%) & ROC AUC \\
    Full attention & $93.24\pm4.44$ & $86.37\pm5.48$ & $0.7382\pm0.0189$ \\
    GDN hybrid & $95.74\pm3.25$ & $92.07\pm2.91$ & $0.7625\pm0.0229$ \\
    \bottomrule
  \end{tabularx}
  \caption{\textbf{Toy-task setup and results.} Scores are final-checkpoint means $\pm$ standard deviations over five paired seeds. Within each pair, both models saw the same training and held-out examples.}
  \label{tab:toy-hybrid-results}
\end{table}

\subsection{Scope of the theoretical rationale}\label{app:hybrid-theory}
Olmo Hybrid's Theorem 1 (State-Based Recall Separation) separates hybrid state-based recall from pure recurrent and pure attention models under its formal assumptions~\citep{merrill2026olmohybrid}. The analysis uses fixed-depth models, fixed-size recurrent state and $O(\log n)$-bit arithmetic. Its construction uses GDN with negative eigenvalues and averaging-hard attention; the transformer separation assumes $\mathrm{TC}^{0}\ne\mathrm{NC}^{1}$. Theorem 3 gives a broader expressivity result with polynomial padding, compared with the attention-only bound in Theorem 2. These results motivate combining state tracking with retrieval.

\subsection{Numerical predictions and late-fusion training time}\label{app:numeric-readout}
\textbf{Numerical predictions.} For each of the seven digit positions, we average the digits 0 through 9 using their predicted probabilities. We multiply each average by its place value for the target, sum the seven terms, and multiply by $P(+)-P(-)$, the expected sign.

\textbf{Late-fusion training time.} We reused embeddings from the jointly trained NuFormer 1.1 credit-card decoder to fit a new fusion head (Figure~\ref{fig:appendix-fusion-comparison}). We tested the original tabular feature set and several changes to it (Table~\ref{tab:fusion-training-time}). With the original features, we observed no drop in test ROC AUC relative to joint training.

\begingroup
\edef\fusionPreviousFigure{\arabic{figure}}
\renewcommand{\thefigure}{\thesection.\arabic{figure}}
\renewcommand{\theHfigure}{fusion.\arabic{figure}}
\setcounter{figure}{0}
\begin{figure}[htbp]
  \centering
  \includegraphics{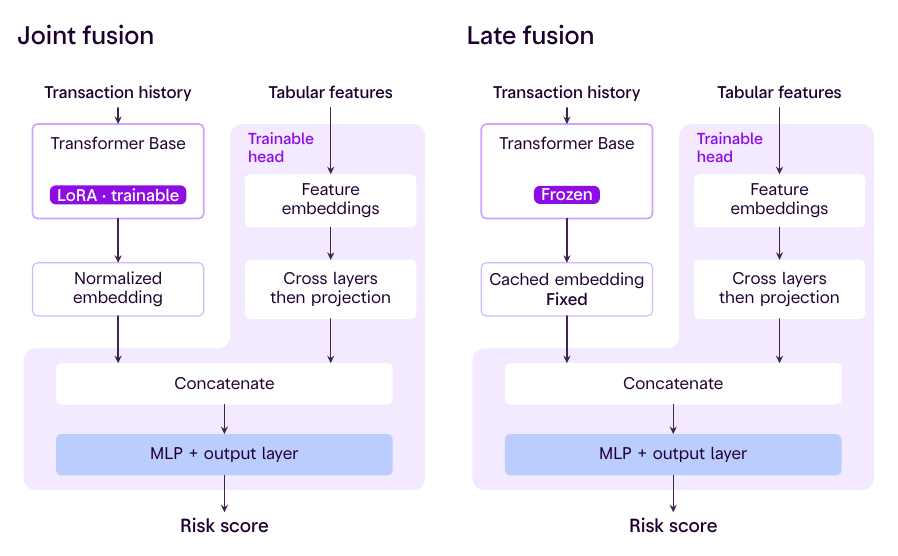}
  \caption{\textbf{Joint fusion adapts sequence representations; late fusion keeps them fixed.} NuFormer 1.0 trains LoRA adapters and the head together, with base weights frozen~\citep{braithwaite2026nuformer}. The NuFormer 2.0 teacher head uses cached embeddings. Both apply cross layers only to tabular features before concatenation. NuFormer 1.0 normalizes the final non-padding-token embedding.}
  \label{fig:appendix-fusion-comparison}
\end{figure}
\FloatBarrier
\setcounter{figure}{\fusionPreviousFigure}
\endgroup

\begin{table}[htbp]
  \centering
  \small
  \begin{tabular*}{\linewidth}{@{\extracolsep{\fill}}lrrr@{}}
    \toprule
    Feature set & Joint training & Head on cached embeddings & Speedup \\
    \midrule
    Modified & 15 h (32 B200s) & 1.4--1.5 h (1 L4 + CPUs) & 10.0--10.7$\times$ \\
    Original & 97 h (64 B200s) & 5 h (1 L4 + CPUs) & 19.4$\times$ \\
    \bottomrule
  \end{tabular*}
  \caption{\textbf{Fusion training time.} Times run from the first to the last logged training loss and exclude preprocessing and embedding generation. Generating the training embeddings for the original-feature run took about 15 hours on 48 B200 GPUs.}
  \label{tab:fusion-training-time}
\end{table}

\FloatBarrier

\subsection{Decoder projections and biases}\label{app:decoder-components}
NuFormer 1.0 packs query, key and value into one projection. The hybrid decoders project them separately at runtime. Only 1.0 uses biases in its attention and feed-forward projections. GDN learns a separate offset (\texttt{dt\_bias}) for recurrent decay.

We split the packed query and gate weights when converting the NuFormer 2.1 checkpoint. The sigmoid gate acts before the softmax block’s output projection. All decoders normalize before each mixer and feed-forward network and after the final block. The hybrid decoders normalize softmax queries and keys per head.
\FloatBarrier

\subsection{Training recipes and objective definitions}\label{app:training-recipes}\label{sec:optimizers-schedules}
Both models use the base learning rates, global batches and schedule shapes in Table~\ref{tab:training-schedules}. We started fine-tuning NuFormer 2.1 at 32K context with a fresh optimizer.

\begin{table}[htbp]
  \centering
  \small
  \begin{tabular}{@{}llrrr@{}}\toprule
  Model & Stage & Context (tokens) & Warmup (updates) & Weight decay \\
  \midrule
  2.1 & Pretraining & 8K & 300 & 0.1 \\
  2.1 & Fine-tuning & 32K & 418 & 0.1 \\
  2.0 & Pretraining & 4K & 2,000 & 0.1 \\
  2.0 & Fine-tuning & 16K & 2,000 & 0.01 \\
  \bottomrule\end{tabular}
  \caption{Context length, linear warmup and weight decay by training stage.}
  \label{tab:reference-training-schedules}
\end{table}

\textbf{Binary loss.} We pretrained NuFormer 2.1 using token loss alone. Padding contributes zero loss, but every aligned position counts in the denominator. Fine-tuning gives equal weight to token loss over nonignored targets (including the outcome) and binary cross-entropy on the logit difference $z_{+}-z_{-}$. Positive labels have weight 2 and negatives weight 1. The denominator counts eligible outcomes before weighting. The data loader encodes any label other than 1 as negative, so missing labels must be filtered upstream.

\textbf{Numeric loss.} For numeric prediction, we use token cross-entropy alone, averaged over supervised tokens. Each example contributes its history once. Only observed outcomes contribute prompt, sign and digit targets.
\FloatBarrier

\FloatBarrier

\section{Additional results}\label{app:d}

\subsection{Extended credit-card production evaluation}\label{sec:extended-production-eval}

\begin{figure}[!htbp]
    \centering
    \includegraphics{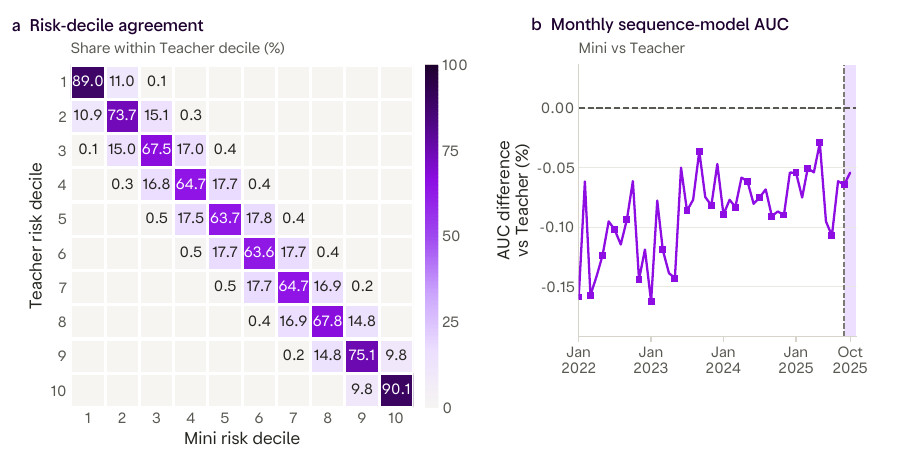}
    \caption{Credit-card deployment diagnostics~\citep{smallcreditmodels}. \textbf{(a)} Late-fusion risk-decile agreement on held-out, out-of-time observations. Rows show percentages within the teacher's deciles; thresholds are model-specific. \textbf{(b)} Monthly relative ROC AUC difference (\%) between Mini and teacher sequence models for six-month default prediction (10M historical observations). The dashed line marks the end of training (31 August 2025). Results are retrospective point estimates.}
    \label{fig:production-deployment-supplement}
    \label{fig:production-band-migration}
    \label{fig:production-monthly-sequence}
\end{figure}

We extend the credit-card evaluation in Section~\ref{sec:11} by examining risk-band assignments and monthly predictive quality. Figure~\ref{fig:production-deployment-supplement}(a) shows how often the teacher and Mini late-fusion systems assign the same observations to the same or neighboring risk deciles. Panel~(b) tracks the sequence-model AUC gap before and after the training cutoff. These retrospective diagnostics complement aggregate AUC.

\begin{figure}[!htbp]
    \centering
    \includegraphics{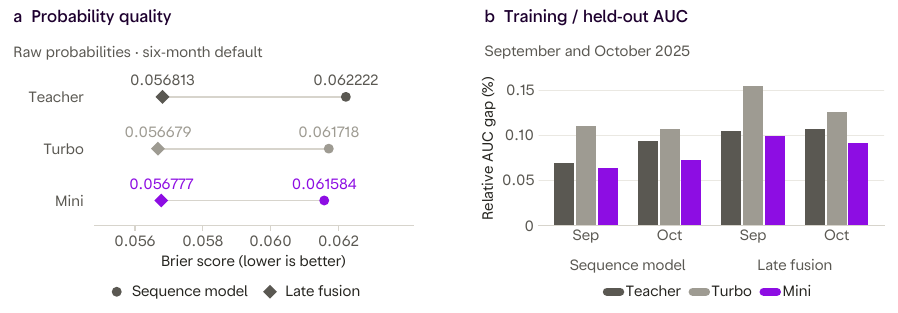}
    \caption{Credit-card probability quality and population comparison~\citep{smallcreditmodels}. \textbf{(a)} Six-month Brier scores on held-out, out-of-time observations, using raw probabilities without recalibration; lower is better. \textbf{(b)} Relative six-month ROC AUC gaps, $100(\mathrm{AUC}_{\mathrm{training}}/\mathrm{AUC}_{\mathrm{heldout}}-1)$, for September and October 2025. Positive gaps indicate higher AUC on training-account observations. The populations contain different accounts; results are point estimates without confidence intervals.}
    \label{fig:production-diagnostics}
\end{figure}

\textbf{Probability quality.} We assessed probability quality using six-month Brier scores without recalibration (Figure~\ref{fig:production-diagnostics}a).

\textbf{Risk-band agreement.} We measured risk-band agreement by comparing how often the two late-fusion systems assigned an observation to the same numbered band (Figure~\ref{fig:production-deployment-supplement}a). For the out-of-sample, out-of-time population, that share ranged from 63.6\% to 90.1\% across the teacher's bands; most other observations were assigned to an adjacent band. Because each model defines its own thresholds, this agreement concerns relative ranking and does not imply identical decisions at a fixed policy threshold.

\textbf{Account populations.} To compare account populations, we evaluated held-out-account observations alongside 1,480,705 observations from accounts present in training~\citep{smallcreditmodels}. Figure~\ref{fig:production-diagnostics}b gives the relative six-month ROC AUC gaps for the teacher, Turbo, and Mini in September and October 2025. Differences in training volume, initialization, and supervision prevent attributing these gaps to model capacity alone.

\textbf{Inference job timings.} Section~\ref{sec:11} reports production throughput in rows per second, measured with length buckets and a batch size selected for each bucket. In a separate comparison of production jobs on a common out-of-time workload, we recorded 6,520.60\,s for the teacher and 1,551.56\,s for Mini, a $4.20\times$ speedup. We then retuned Mini's length buckets, reducing its elapsed time to 1,481\,s and increasing the speedup to $4.40\times$.

\textbf{Deployment configuration.}\label{sec:deployment-configuration} We selected Mini for the credit-card deployment~\citep{smallcreditmodels}. It replaced the sequence teacher of approximately 508 million parameters with a student of 134 million parameters. Depth fell from the teacher's 28 layers to six, while hidden width and maximum context remained at 1,024 and 16K tokens, respectively. We initialized Mini from random weights and distilled it from the frozen, fine-tuned teacher on about 237M examples, twice the teacher's fine-tuning count. This is a separate, larger run than the 143.6M-example comparison in Section~\ref{sec:10}.

The prediction system combines sequence embeddings with tabular features through late fusion. We distilled both the sequence model and the late-fusion predictions. The student fusion network received Mini's embeddings and tabular features, and was trained using observed labels and teacher late-fusion scores. The teacher and student fusion networks used the same architecture~\citep{smallcreditmodels}.

Daily scoring used the student system, while model preparation still required teacher computation. The resulting cost tradeoff combines teacher preparation and additional student training with less expensive repeated inference.

\subsection{Sequence architecture at fixed context}
\begin{figure}[H]
  \centering
  \includegraphics{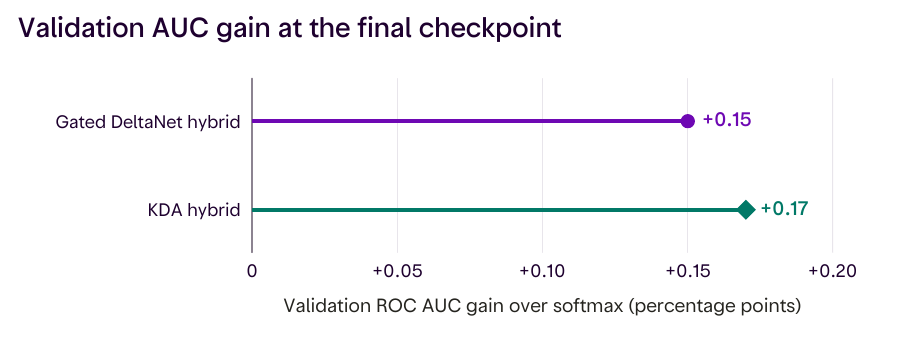}
  \caption{\textbf{Sequence architecture at a 4K-token context.} Each model had a training budget of approximately 41 billion tokens. Final validation ROC AUC gains for the Gated DeltaNet and Kimi Delta Attention (KDA) hybrids~\citep{kimi2025linear} are relative to full attention.}
  \label{fig:results-architecture}
\end{figure}

At a fixed 4K-token context, both hybrid architectures exceeded the full-attention baseline at the final checkpoint (Figure~\ref{fig:results-architecture}).

\FloatBarrier

\section{Distillation methods and supplementary results}\label{app:e}

This appendix supports the compression study in Section~\ref{sec:10}. It gives the architecture-search formulation, candidate catalog, and controlled distillation protocol and results.

\subsection{Hardware-aware architecture search}\label{sec:formulation}
We included dense BF16 execution and supported pruning or quantization policies in our architecture search~\citep{smallcreditmodels}. A policy $c$ is eligible only when its operations fit the candidate geometry and the target hardware and software. Keeping dense execution in the search makes further compression optional.

We estimated latency from component measurements over a finite catalog of executable geometries and policies. We included inference-time conversion and layout operations in the profiles, capturing shape-dependent performance and runtime overhead beyond parameter or operation counts.

Geometry $q$ specifies residual width, MLP width and head geometry. We used a three-GDN/one-SDPA pattern, truncated at the selected depth, without explicit positional embeddings. Within each tier, we fixed vocabulary, context length, batch size and embedding tying. Turbo and Mini have untied embedding and output weights; Extra Mini and Nano tie them.

For each valid $(q,c)$, we varied total depth $L$ and SDPA count $m$, leaving $L-m$ GDN blocks. The dense-parent parameter count $P_0$ is affine in $(L,m)$. Estimated BF16 latency $\widehat T_0$ and policy-specific latency $\widehat T_c$ each sum a fixed model-level cost and complete-block costs, including MLPs. For nominal parameter target $x>0$, we solved:
\begin{equation}
\begin{aligned}
 \min_{L,m,e}\quad
 &\frac{(1-\alpha)\widehat T_0+\alpha\widehat T_c}{T_{\mathrm{ref}}}
   +\lambda\frac{e}{x}\\
 \text{s.t.}\quad
 &L_{\min}\le L\le L_{\max},\\
 &4m\le L\le4m+3,\\
 &e\ge P_0-x,\quad e\ge x-P_0,\\
 &L,m\in\mathbb Z_{\ge0},\quad e\ge0.
\end{aligned}
\label{eq:grouped-block-milp}
\end{equation}
The block-count constraint gives $m=\lfloor L/4\rfloor$, as required by the truncated hybrid pattern, and every tier uses $L_{\min}=6$. The weight $\alpha\in[0,1]$ mixes dense and policy-specific latency estimates; $\lambda\ge0$ penalizes deviation from the parameter target. The variable $e$ bounds $|P_0-x|$, with no hard parameter band. The positive latency normalization $T_{\mathrm{ref}}$ is common to all options in a search.

We evaluated each $(\alpha,\lambda)$ setting across all valid geometry--policy pairs. By comparing their objectives and varying the weights, we obtained candidates for end-to-end runtime and memory checks, followed by distillation and predictive evaluation. We express compression speedups relative to each candidate's dense baseline; the inverse relation between latency and throughput assumes identical input batches.

\subsection{Candidate architectures}\label{sec:compressed_model_variants}
We searched four dense-parent scales: approximately 508M parameters for Turbo, 133.8M for Mini, 14.26M for Extra Mini and 3M for Nano~\citep{smallcreditmodels}. We profiled components on one B200 GPU with batch size 8 and context length 16K. The catalog uses a 32,770-token vocabulary, the hybrid pattern and embedding-tying choices above, and a six-layer minimum.

We combined $\alpha\in\mathcal A=\{0,0.25,0.5,0.75,1\}$ with $\lambda\in\{1,3,10\}$, giving 15 settings per tier, and used $\lambda=3$ for the primary analysis. Table~\ref{tab:candidate-architectures} lists all nine selected architectures and their complete selecting-pair assignments. Here $\mathcal A_+=\{0.25,0.5,0.75,1\}$, and parameter counts describe dense parents before compression.

\begin{table}[t]
\centering
\small
\setlength{\tabcolsep}{4pt}
\renewcommand{\arraystretch}{1.13}
\begin{tabular*}{\textwidth}{@{\extracolsep{\fill}}lrrrrccrcc@{}}
\toprule
& \multicolumn{3}{c}{Backbone} &
\multicolumn{3}{c}{Attention geometry} &
& \multicolumn{2}{c}{Selecting weights} \\
\cmidrule(lr){2-4}\cmidrule(lr){5-7}\cmidrule(l){9-10}
Model & $d$ & $L$ & $f$ & $n_G/n_S$ & $h_G$ &
$(h_Q/h_{KV})\!\times\!d_h$ & $P_0$ (M) & $\alpha$ & $\lambda$ \\
\midrule
\multicolumn{10}{@{}l}{\textit{Turbo: target 508.000M; untied embedding and output weights}} \\
C1 & 2,048 & 6 & 8,064 & $5/1$ & 12 & $16/8\times128$ & 507.330 & $\mathcal A_+$ & $\{1,3,10\}$ \\
C2 & 2,048 & 6 & 8,096 & $5/1$ & 12 & $16/8\times128$ & 508.509 & $0$ & $\{1,3,10\}$ \\
\addlinespace[4pt]
\multicolumn{10}{@{}l}{\textit{Mini: target 133.765M; untied embedding and output weights}} \\
C1 & 1,280 & 6 & 272 & $5/1$ & 12 & $8/4\times128$ & 133.645 & $0$ & $\{3,10\}$ \\
C2 & 768 & 6 & 4,064 & $5/1$ & 9 & $6/3\times128$ & 126.106 & $0$ & $1$ \\
C3 & 1,280 & 6 & 256 & $5/1$ & 12 & $8/4\times128$ & 133.276 & $0.25$ & $1$ \\
C4 & 1,024 & 6 & 1,728 & $5/1$ & 12 & $8/4\times128$ & 133.765 & $\mathcal A_+$ & $\{3,10\}$ \\
   &      &   &      &       &    &
   &         & $\{0.5,0.75,1\}$ & $1$ \\
\addlinespace[4pt]
\multicolumn{10}{@{}l}{\textit{Extra Mini: target 14.263M; tied embedding and output weights}} \\
C1 & 256 & 6 & 800 & $5/1$ & 3 & $2/1\times128$ & 14.266 & $\mathcal A$ & $\{3,10\}$ \\
C2 & 256 & 6 & 768 & $5/1$ & 3 & $2/1\times128$ & 14.118 & $\mathcal A$ & $1$ \\
\addlinespace[4pt]
\multicolumn{10}{@{}l}{\textit{Nano: target 3.000M; tied embedding and output weights}} \\
C1 & 64 & 6 & 624 & $5/1$ & 1 & $2/1\times32$ & 3.000 & $\mathcal A$ & $\{1,3,10\}$ \\
\bottomrule
\end{tabular*}
\caption{Candidate architectures and all selecting pairs in the tested grid~\citep{smallcreditmodels}. The search weight $\alpha$ mixes dense and optimized latency estimates, while $\lambda$ penalizes deviation from the dense-parent parameter target.}
\label{tab:candidate-architectures}
\end{table}

Every selected candidate has six layers: five GDN blocks and one SDPA block. Turbo changes only MLP width, with C2 selected by the dense-only objective and C1 by every tested positive $\alpha$. Mini C1 and C3 combine wide residual streams with narrow MLPs; C2 instead uses a smaller residual width and wider MLPs. C2 is 5.73\% below its parameter target and appears only at $(\alpha,\lambda)=(0,1)$, where the budget penalty is weakest.

For Extra Mini, $\lambda$ changes the selected MLP width without changing the remaining geometry. Nano has one selected architecture, close to 3M parameters, across all 15 settings. Both tiers select BF16 execution. These outcomes describe the latency objective within the finite catalog. Predictive quality still requires distillation and evaluation; neither the parameter target nor the six-layer solution establishes AUC retention.

\subsection{Controlled distillation: training and evaluation}\label{app:controlled-distillation}
We compute two distillation losses from the divergence between the teacher's and student's predictive distributions: $\mathcal{L}_{\mathrm{KD,act}}$ averages over label-prediction positions only, whereas $\mathcal{L}_{\mathrm{KD,all}}$ averages over all valid prediction positions, including label positions. The mixing weight $w$ controls the relative contributions of these two losses:
\begin{equation}
\mathcal{L}_{\mathrm{KD}}(w) = w\,\mathcal{L}_{\mathrm{KD,act}} + (1-w)\,\mathcal{L}_{\mathrm{KD,all}}, \qquad w \in [0,1].
\label{eq:distill}
\end{equation}
We combined this distillation term with observed-label supervision to obtain the training objective:
\begin{equation}
\begin{split}
\mathcal{L} = {} & \alpha(t)\,\mathcal{L}_{\mathrm{KD}}(w) \\
& + (1-\alpha(t))\left(0.5\,\mathcal{L}_{\mathrm{CE,all}} + 0.5\,\mathcal{L}_{\mathrm{BCE,label}}\right).
\end{split}
\label{eq:controlled-kd-objective}
\end{equation}
The supervised terms were held fixed while varying the action weight. Therefore, $w{=}0$ did not remove task-label supervision, while $w{=}1$ restricted the distillation component to action-token positions only.

In the online action-weight ablation, we used teacher predictions restricted to the top 16 vocabulary entries, temperature 1.5, skew reverse Kullback-Leibler divergence loss with skew parameter 0.1, and FP32 divergence computation~\citep{smallcreditmodels}. We held the KD coefficient $\alpha(t)$ at zero for the first 10\% of training, increased it linearly to 0.9 over the next 5\%, then kept it fixed. We trained with Muon using learning rate $6\times10^{-4}$, weight decay 0.01, 2,000 warmup updates and cosine decay, with a 16K-token context and global batch 256. Within each architecture, we held initialization, data seed 42, training budget, optimizer, schedules and hardware layout fixed across action weights.

We averaged the two KD terms in Equation~\ref{eq:distill} independently over their valid positions, excluding padding and ignored labels. The all-position term includes action labels. The action term uses the causal output before the observed label, so that label is absent from its prediction context. The endpoint paths are all-position KD at $w{=}0$ and action-only KD at $w{=}1$. Teacher top-16 indices define the shared vocabulary support; we renormalized teacher and student distributions on that support after temperature scaling. Distributional losses retain the squared-temperature multiplier.

The KD coefficient $\alpha(t)$ is separate from the architecture-search weight in Appendix~\ref{sec:formulation}. At its target of 0.9, observed-label supervision contributes $0.05\mathcal{L}_{\mathrm{CE,all}}+0.05\mathcal{L}_{\mathrm{BCE,label}}$ for every $w$. Sequence cross-entropy therefore remains active during action-only distillation.

We trained Mini and Extra Mini on eight B200 GPUs with four sequences per GPU and eight accumulation steps with global batch 256. We validated approximately every 5\% of an epoch and selected each experiment's test checkpoint by its maximum validation AUC.

We ran test inference with BF16, batch four, context length 16,384 and eight independent inference actors per model. Before scoring, we checked predictions for unique, non-null account/timestamp keys, exact observation and label alignment with the source data, and finite scores in $[0,1]$. We express relative test-AUC changes using the main text's percentage definition and fixed teacher reference.

\subsubsection{Task-specific distillation}\label{app:task-specific-distillation}

\begin{figure}[!htbp]
    \centering
    \includegraphics{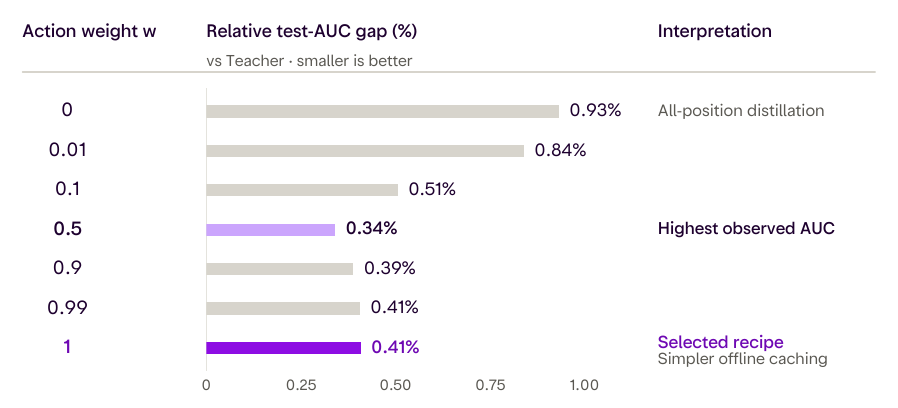}
    \caption{Mini action-weight study (10M training examples, one seed)~\citep{smallcreditmodels}. Bars show the relative test ROC AUC deficit from the fixed teacher reference, $100(1-\mathrm{AUC}_{\mathrm{Mini}}/\mathrm{AUC}_{\mathrm{teacher}})$, using each run's best validation-AUC checkpoint. Smaller gaps indicate higher AUC.}
    \label{fig:mini-action-weight}
\end{figure}

We evaluated action weighting in the controlled 10M-example study described in Section~\ref{sec:10-distillation}. For Mini, the relative test-AUC gap to the teacher narrowed from $0.93\%$ at $w=0$ to $0.34\%$ at $w=0.5$ in this single-seed study (Figure~\ref{fig:mini-action-weight})~\citep{smallcreditmodels}. At $w=1$, the gap was $0.41\%$; we selected this setting for our offline recipe to simplify caching action-only teacher predictions.

We logged the supervised losses in Table~\ref{tab:extra-mini-validation-components} separately before mixture weighting where lower values are better. The lowest sequence cross-entropy occurs at the intermediate action weight. These observations do not support a monotonic decline in next-token modeling as the action weight increases.

\noindent\begin{minipage}{\linewidth}
    \centering
    \small
    \renewcommand{\arraystretch}{1.1}
    \setlength{\tabcolsep}{4pt}
    \begin{tabular}{@{}rrr@{}}
        \toprule
        $w$ & Sequence CE & Label BCE \\
        \midrule
        0 & 0.425783 & 0.272651 \\
        0.5 & \textbf{0.421170} & \textbf{0.265917} \\
        1 & 0.429326 & 0.265998 \\
        \bottomrule
    \end{tabular}
    \captionof{table}{Extra Mini validation losses before mixture weighting~\citep{smallcreditmodels}. Lower values are better; bold indicates the lowest value in each loss column.}
    \label{tab:extra-mini-validation-components}
\end{minipage}

\FloatBarrier

\clearpage
\begingroup
\newcommand{\creditrow}[2]{\par\noindent
  \begin{minipage}[t]{.228\linewidth}\raggedright\bfseries #1\end{minipage}\hfill
  \begin{minipage}[t]{.745\linewidth}\raggedright #2\end{minipage}\par\addvspace{8pt}}
\newcommand{\creditheading}[1]{\par\addvspace{15pt}{\large\bfseries\color{nuPurple700}#1\par}\nobreak\vspace{7pt}}
\pdfbookmark[0]{Authors}{authors-bookmark}
\hypertarget{paper-authors}{}
\section*{Authors and contributions}
\fontsize{10.0}{13.5}\selectfont\setlength{\parskip}{0pt}
\creditheading{NuFormer research and development (AI Core)}
\creditrow{Core research}{Aman~Gupta, Shao~Tang, Daniel~Braithwaite, Abhishek~Patnia, Taylor~Foust, Fábio~Souza, Gregory~Dexter, Marcelo~Buga, Brian~Zanfelice, Wenhui~Zhu, R.~Austin~McEver, Arissa~Yoshida, André~Santos, Wendy~Wang, Ozan~Sayin}
\creditrow{Model development\\and evaluation}{Misael~Cavalcanti, Gustavo~Millen, Nicolas~Gomes, João~Dias, Stelios~Karvanis, Amin~Hosseiny~Marani, Arthur~Baia, Willians~Cassiano~de~F.~Abreu, Leonardo~Neves, Pietro~Golfeto}
\creditrow{Data and\\infrastructure}{Gustavo~Vieira, Neriton~Tolentino, Gabriel~Gandour, Guilherme~Miguel, Artur~Lima, Samuel~E.~Vendramini, Eduardo~Simplício, Arthur~C.~S.~Mota, Vinícius~Freitas, Nithin~Reddy, Matthew~Doerksen, Henrique~Fernandes, Alvaro~Tedeschi, Lucas~Ikeda}
\creditrow{Product operations}{Christine~Lin, Louise~Farias, Fernando~Prado}
\creditheading{Leadership}
\noindent Sarabjeet~Singh, Abhishek~Shivanna, Rahul~Samir~Mehta, Gustavo~Millen,\\
Hiroto~Udagawa, Helder~Dias, Daniel~Silva, Rohan~Ramanath\par
\creditheading{Nubank partner teams}
\creditrow{Core Limit Policies}{Guilherme~Peixoto, Rick~Slangen, Vitor~Santa~Rosa}
\creditrow{Lending}{Ivanildo~Santos, Juliana~Cesaro, Edmar~Rezende, Isabela~Ramos, Juliano~G.~de~Oliveira, Arthur~Goes, Diego~Lee, Carlos~Fernandes, Renata~Andrade, Bruna~Alves, Luiza~Mattoso, Júlia~Lima, Raphael~Salles, Daniel~Bion, Andre~Galliez, Jonas~Araujo}
\creditrow{Lending New Markets}{Andryw~Ramos, Daniel~Falbel}
\creditrow{Credit Strategy}{Tarso~Sartori, Diandra~Kubo, Luiza~Padilha, Hamadys~Benavides}
\creditrow{Evaluations}{Angelo~Carmignani, Camila~F.~S.~Campos, Denis~Reis, Rafael~Hauy, Felipe~Frigeri, Diego~Cosavalente, Isabela~Araujo, Pedro~Schoen, Pedro~Lealdino, Vinicius~Oliveira, Fabiana~Suarez}
\creditrow{Partner leadership}{Gabriel~Bessa, Daniel~Seerig, Alexandre~Floriano, Luis~Weitzel, Steve~Bainbridge, Jeremy~Selesner}
\endgroup


\begin{thebibliography}{45}
\providecommand{\natexlab}[1]{#1}
\providecommand{\url}[1]{\texttt{#1}}
\expandafter\ifx\csname urlstyle\endcsname\relax
  \providecommand{\doi}[1]{doi: #1}\else
  \providecommand{\doi}{doi: \begingroup \urlstyle{rm}\Url}\fi

\bibitem[Babaev et~al.(2022)Babaev, Ovsov, Kireev, Ivanova, Gusev, Nazarov, and
  Tuzhilin]{babaev2022coles}
Dmitrii Babaev, Nikita Ovsov, Ivan Kireev, Maria Ivanova, Gleb Gusev, Ivan
  Nazarov, and Alexander Tuzhilin.
\newblock {CoLES}: Contrastive learning for event sequences with
  self-supervision.
\newblock In \emph{Proceedings of the 2022 International Conference on
  Management of Data}, 2022.
\newblock \doi{10.1145/3514221.3526129}.
\newblock URL \url{https://arxiv.org/abs/2002.08232v3}.

\bibitem[Bercovich et~al.(2025)Bercovich, Ronen, Abramovich, Ailon, Assaf,
  Dabbah, Galil, Geifman, Geifman, Golan, Haber, Karpas, Koren, Levy,
  Molchanov, Mor, Moshe, Nabwani, Puny, Rubin, Schen, Shahaf, Tropp, Argov,
  Zilberstein, and El-Yaniv]{bercovich2025puzzle}
Akhiad Bercovich, Tomer Ronen, Talor Abramovich, Nir Ailon, Nave Assaf,
  Mohammed Dabbah, Ido Galil, Amnon Geifman, Yonatan Geifman, Izhak Golan,
  Netanel Haber, Ehud~Dov Karpas, Roi Koren, Itay Levy, Pavlo Molchanov, Shahar
  Mor, Zach Moshe, Najeeb Nabwani, Omri Puny, Ran Rubin, Itamar Schen, Ido
  Shahaf, Oren Tropp, Omer~Ullman Argov, Ran Zilberstein, and Ran El-Yaniv.
\newblock Puzzle: Distillation-based {NAS} for inference-optimized {LLMs}.
\newblock In \emph{Proceedings of the 42nd International Conference on Machine
  Learning}, volume 267 of \emph{Proceedings of Machine Learning Research},
  pages 3806--3830. PMLR, 2025.
\newblock URL \url{https://proceedings.mlr.press/v267/bercovich25a.html}.

\bibitem[Braithwaite et~al.(2025)Braithwaite, Cavalcanti, McEver, Udagawa,
  Silva, Ramanath, Meneses, Yoshida, Wingert, Ramos, Zanfelice, and
  Gupta]{braithwaite2026nuformer}
D.~T. Braithwaite, Misael Cavalcanti, R.~Austin McEver, Hiroto Udagawa, Daniel
  Silva, Rohan Ramanath, Felipe Meneses, Arissa Yoshida, Evan Wingert, Matheus
  Ramos, Brian Zanfelice, and Aman Gupta.
\newblock Your spending needs attention: Modeling financial habits with
  transformers.
\newblock arXiv:2507.23267v3, 2025.
\newblock URL \url{https://arxiv.org/abs/2507.23267v3}.
\newblock Revision 3, 29 October 2026; NuFormer 1.0 predecessor paper.

\bibitem[Burakov(2026)]{burakov2026eventgpt}
Denis Burakov.
\newblock {EventGPT}: Next-event pretraining on banking customer histories.
\newblock arXiv:2611.03302v1, 2026.
\newblock URL \url{https://arxiv.org/abs/2611.03302v1}.

\bibitem[Chetlapalli and Yao(2026{\natexlab{a}})]{plaid2026sequential}
Raghu Chetlapalli and Wen Yao.
\newblock Learning the grammar of money with a sequential foundation model.
\newblock Plaid engineering blog, June 2026{\natexlab{a}}.
\newblock URL \url{https://plaid.com/blog/sequential-foundation-model/}.
\newblock 25 June 2026.

\bibitem[Chetlapalli and Yao(2026{\natexlab{b}})]{plaid2026transaction}
Raghu Chetlapalli and Wen Yao.
\newblock Building a transaction foundation model to power intelligent finance.
\newblock Plaid engineering blog, April 2026{\natexlab{b}}.
\newblock URL
  \url{https://plaid.com/blog/building-transaction-foundation-model-intelligent-finance/}.
\newblock 2 April 2026.

\bibitem[{Dao AI Lab}(n.d.)]{daoailab2026quack}
{Dao AI Lab}.
\newblock {QuACK}: A quirky assortment of {CuTe} kernels.
\newblock GitHub repository, n.d.
\newblock URL \url{https://github.com/Dao-AILab/quack}.
\newblock Accessed 24 November 2026.

\bibitem[Dou et~al.(2025)Dou, Jiang, Zhang, et~al.]{dou2025transactiongpt}
Yingtong Dou, Zhimeng Jiang, Tianyi Zhang, et~al.
\newblock {TransactionGPT}.
\newblock arXiv:2511.08939v2, 2025.
\newblock URL \url{https://arxiv.org/abs/2511.08939v2}.
\newblock Revision 2, 2 March 2026.

\bibitem[Fadeev et~al.(2025)Fadeev, Mollaev, Shestov, Zoloev, Sakhno, Korolev,
  Kireev, Savchenko, and Makarenko]{fadeev2025latte}
Egor Fadeev, Dzhambulat Mollaev, Aleksei Shestov, Omar Zoloev, Artem Sakhno,
  Dmitry Korolev, Ivan Kireev, Andrey Savchenko, and Maksim Makarenko.
\newblock {LATTE}: Learning aligned transactions and textual embeddings for
  bank clients.
\newblock arXiv:2508.10021v4, 2025.
\newblock URL \url{https://arxiv.org/abs/2508.10021v4}.

\bibitem[{Flash Linear Attention contributors}(n.d.)]{flashlinearattention}
{Flash Linear Attention contributors}.
\newblock Flash linear attention.
\newblock GitHub repository, n.d.
\newblock URL \url{https://github.com/fla-org/flash-linear-attention}.
\newblock Accessed 24 November 2026.

\bibitem[Flinter(2026)]{flinter2026mastercard}
Steve Flinter.
\newblock Meet {Mastercard}'s new generative {AI} model.
\newblock Mastercard technical blog, March 2026.
\newblock URL
  \url{https://www.mastercard.com/global/en/news-and-trends/stories/2026/mastercard-new-generative-ai-model.html}.
\newblock 17 March 2026.

\bibitem[{GLM-5 Team}(2026)]{glm5team2026glm5}
{GLM-5 Team}.
\newblock {GLM-5}: From vibe coding to agentic engineering.
\newblock arXiv:2602.15763v2, February 2026.
\newblock URL \url{https://arxiv.org/abs/2602.15763v2}.
\newblock Revision 2, 24 February 2026.

\bibitem[Hatamizadeh et~al.(2026)Hatamizadeh, Choi, and
  Kautz]{hatamizadeh2026gateddeltanet2}
Ali Hatamizadeh, Yejin Choi, and Jan Kautz.
\newblock {Gated DeltaNet-2}: Decoupling erase and write in linear attention.
\newblock arXiv:2605.22791v2, 2026.
\newblock URL \url{https://arxiv.org/abs/2605.22791v2}.
\newblock Revision 2, 6 November 2026; accepted at NeurIPS 2026.

\bibitem[Jordan et~al.(2024)Jordan, Jin, Boza, You, Cesista, Newhouse, and
  Bernstein]{jordan2024muon}
Keller Jordan, Yuchen Jin, Vlado Boza, Jiacheng You, Franz Cesista, Laker
  Newhouse, and Jeremy Bernstein.
\newblock {Muon}: An optimizer for hidden layers in neural networks, 2024.
\newblock URL \url{https://kellerjordan.github.io/posts/muon/}.

\bibitem[{Kimi Team}(2025)]{kimi2025linear}
{Kimi Team}.
\newblock {Kimi Linear}: An expressive, efficient attention architecture.
\newblock arXiv:2510.26692v2, 2025.
\newblock URL \url{https://arxiv.org/abs/2510.26692v2}.

\bibitem[Li et~al.(2025)Li, Zhang, Chen, Li, Wang, Kong, Wang, Huang, and
  Tan]{li2025panther}
Guilin Li, Yun Zhang, Xiuyuan Chen, Chengqi Li, Bo~Wang, Linghe Kong, Wenjia
  Wang, Weiran Huang, and Matthias Hwai~Yong Tan.
\newblock {PANTHER}: Generative pretraining beyond language for sequential user
  behavior modeling.
\newblock In \emph{Advances in Neural Information Processing Systems},
  volume~38, 2025.
\newblock \doi{10.52202/085713-5462}.
\newblock URL \url{https://doi.org/10.52202/085713-5462}.

\bibitem[Liu et~al.(2023)Liu, Zaharia, and Abbeel]{liu2023ringattention}
Hao Liu, Matei Zaharia, and Pieter Abbeel.
\newblock Ring attention with blockwise transformers for near-infinite context.
\newblock arXiv:2310.01889, 2023.
\newblock URL \url{https://arxiv.org/abs/2310.01889}.

\bibitem[Liu et~al.(2025{\natexlab{a}})Liu, Su, Yao,
  et~al.]{liu2025muonscalable}
Jingyuan Liu, Jianlin Su, Xingcheng Yao, et~al.
\newblock {Muon} is scalable for {LLM} training.
\newblock arXiv:2502.16982, 2025{\natexlab{a}}.
\newblock URL \url{https://arxiv.org/abs/2502.16982}.

\bibitem[Liu et~al.(2025{\natexlab{b}})Liu, Guo, Ji, Chen, Tang, Wang, Zheng,
  and Ao]{liu2025horizon}
Senhao Liu, Zhiyu Guo, Zhiyuan Ji, Yueguo Chen, Yateng Tang, Yunhai Wang,
  Xuehao Zheng, and Xiang Ao.
\newblock Beyond the pre-service horizon: Infusing in-service behavior for
  improved financial risk forecasting.
\newblock In \emph{Proceedings of {IEEE ICDM}}, pages 467--476,
  2025{\natexlab{b}}.
\newblock \doi{10.1109/ICDM65498.2025.00054}.
\newblock URL \url{https://arxiv.org/abs/2509.06385v3}.

\bibitem[Loshchilov and Hutter(2019)]{loshchilov2019adamw}
Ilya Loshchilov and Frank Hutter.
\newblock Decoupled weight decay regularization.
\newblock In \emph{International Conference on Learning Representations}, 2019.
\newblock URL \url{https://arxiv.org/abs/1711.05101}.

\bibitem[{main-horse}(2025)]{mainhorse2025parallelizingmuon}
{main-horse}.
\newblock Various approaches to parallelizing {Muon}.
\newblock Blog post, February 2025.
\newblock URL
  \url{https://web.archive.org/web/20261027171847/https://main-horse.github.io/posts/parallelizing-muon/}.
\newblock Published 23 February 2025; archived copy.

\bibitem[Merrill et~al.(2026)Merrill, Li, Romero,
  et~al.]{merrill2026olmohybrid}
William Merrill, Yanhong Li, Tyler Romero, et~al.
\newblock {Olmo Hybrid}: From theory to practice and back.
\newblock arXiv:2604.03444v4, 2026.
\newblock URL \url{https://arxiv.org/abs/2604.03444v4}.

\bibitem[{Meta}(2025)]{meta2025llama4}
{Meta}.
\newblock {Llama 4} model card.
\newblock Meta model card, April 2025.
\newblock URL
  \url{https://github.com/meta-llama/llama-models/blob/main/models/llama4/MODEL_CARD.md}.
\newblock Released 5 April 2025; Maverick training-token count.

\bibitem[{NVIDIA}(2026)]{nvidia2026nemotron3super}
{NVIDIA}.
\newblock {Nemotron 3 Super}: Open, efficient mixture-of-experts hybrid
  {Mamba-Transformer} model for agentic reasoning.
\newblock NVIDIA technical report, April 2026.
\newblock URL
  \url{https://research.nvidia.com/labs/nemotron/files/NVIDIA-Nemotron-3-Super-Technical-Report.pdf}.
\newblock Report dated 3 April 2026; model released 11 March 2026.

\bibitem[Ostroukhov et~al.(2026)Ostroukhov, Mikhailov, Iashin, Sokolov,
  Akshonov, Protasov, Goncharov, Beloborodov, Mullin, Enzmann, Kolovos,
  Renders, Nesterov, and Repushko]{ostroukhov2026pragma}
Maxim Ostroukhov, Ruslan Mikhailov, Vladimir Iashin, Artem Sokolov, Andrei
  Akshonov, Vitaly Protasov, Andrey Goncharov, Dmitrii Beloborodov, Vince
  Mullin, Roman~Yokunda Enzmann, Georgios Kolovos, Jason Renders, Pavel
  Nesterov, and Anton Repushko.
\newblock {PRAGMA}: Revolut foundation model.
\newblock arXiv:2604.08649v2, 2026.
\newblock URL \url{https://arxiv.org/abs/2604.08649v2}.
\newblock Revision 2, 24 August 2026.

\bibitem[Padhi et~al.(2021)Padhi, Schiff, Melnyk, Rigotti, Mroueh, Dognin,
  Ross, Nair, and Altman]{padhi2021tabformer}
Inkit Padhi, Yair Schiff, Igor Melnyk, Mattia Rigotti, Youssef Mroueh, Pierre
  Dognin, Jerret Ross, Ravi Nair, and Erik Altman.
\newblock Tabular transformers for modeling multivariate time series.
\newblock In \emph{Proceedings of {IEEE ICASSP}}, pages 3565--3569, 2021.
\newblock \doi{10.1109/ICASSP39728.2021.9414142}.
\newblock URL \url{https://arxiv.org/abs/2011.01843v2}.

\bibitem[Patnia et~al.(2026)Patnia, Gupta, and Tang]{patnia2026mfu}
Abhishek Patnia, Aman Gupta, and Shao Tang.
\newblock Squeezing {\textasciitilde}2{\texttimes} {MFU} out of our training
  runs.
\newblock Building Nubank, October 2026.
\newblock URL
  \url{https://building.nu.com/squeezing-2x-mfu-out-of-our-training-runs/}.
\newblock Published 15 October 2026.

\bibitem[{Prism ML}(2026)]{prism2026bonsai}
{Prism ML}.
\newblock {Bonsai 2 Ternary 2B}: {MLX} model card.
\newblock Hugging Face, 2026.
\newblock URL
  \url{https://huggingface.co/prism-ml/Ternary-Bonsai-2-2B-mlx-2bit}.

\bibitem[{PyTorch contributors}(2026)]{pytorch2026fsdp2}
{PyTorch contributors}.
\newblock {PyTorch FSDP2} ({fully\_shard}).
\newblock PyTorch documentation, 2026.
\newblock URL
  \url{https://docs.pytorch.org/docs/stable/distributed.fsdp.fully_shard.html}.
\newblock Accessed 23 November 2026.

\bibitem[{Qwen Team}(2025)]{qwen2025qwen3next}
{Qwen Team}.
\newblock {Qwen3-Next-80B-A3B-Instruct} model card.
\newblock Hugging Face, 2025.
\newblock URL \url{https://huggingface.co/Qwen/Qwen3-Next-80B-A3B-Instruct}.

\bibitem[Raman et~al.(2026)Raman, Manoharan, Thuniki, Kansara, Som, Firouzi,
  Gourgoulias, Hoshing, Kanala, Reiter, Abdul, Chandra, Schmiedl, Anderson, and
  Ganesh]{raman2026lpm}
Natraj Raman, Abhenandhan Manoharan, Vishwasreddy Thuniki, Dhvani Kansara,
  Anirudh Som, Hassan Firouzi, Kostis Gourgoulias, Laukik Hoshing, Sudhir
  Kanala, Austin Reiter, Ebby Abdul, Shantanu Chandra, Ryan Schmiedl, Zack
  Anderson, and Sumitra Ganesh.
\newblock Large payments model.
\newblock arXiv:2611.15814v1, 2026.
\newblock URL \url{https://arxiv.org/abs/2611.15814v1}.

\bibitem[{Reflection Team}(2026)]{reflection2026beam}
{Reflection Team}.
\newblock {Beam} model technical report.
\newblock arXiv:2611.26358v1, November 2026.
\newblock URL \url{https://arxiv.org/abs/2611.26358v1}.

\bibitem[Relvas and Bernardo(2026)]{relvas2026boosting}
Carlos Eduardo~Martins Relvas and Gustavo di~Giovanni Bernardo.
\newblock How much do foundation models add to gradient boosting on financial
  event sequences?
\newblock arXiv:2611.18914v1, 2026.
\newblock URL \url{https://arxiv.org/abs/2611.18914v1}.

\bibitem[Shazeer(2020)]{shazeer2020glu}
Noam Shazeer.
\newblock {GLU} variants improve transformer.
\newblock arXiv:2002.05202, 2020.
\newblock URL \url{https://arxiv.org/abs/2002.05202}.

\bibitem[Shestov et~al.(2025)Shestov, Zoloev, Makarenko, Orlov, Fadeev, Kireev,
  and Savchenko]{shestov2025llm4es}
Aleksei Shestov, Omar Zoloev, Maksim Makarenko, Mikhail Orlov, Egor Fadeev,
  Ivan Kireev, and Andrey Savchenko.
\newblock {LLM4ES}: Learning user embeddings from event sequences via large
  language models.
\newblock arXiv:2508.05688v2, 2025.
\newblock URL \url{https://arxiv.org/abs/2508.05688v2}.

\bibitem[Skalski et~al.(2023)Skalski, Sutton, Burrell, Perez, and
  Wong]{skalski2023purchasing}
Piotr Skalski, David Sutton, Stuart Burrell, Iker Perez, and Jason Wong.
\newblock Towards a foundation purchasing model: Pretrained generative
  autoregression on transaction sequences.
\newblock In \emph{Proceedings of the Fourth ACM International Conference on AI
  in Finance}, 2023.
\newblock \doi{10.1145/3604237.3626850}.
\newblock URL \url{https://arxiv.org/abs/2401.01641v2}.

\bibitem[{Stripe}(2025)]{stripe2025payments}
{Stripe}.
\newblock Applied {AI}: Delivering on growth.
\newblock Stripe Sessions technical presentation and transcript, 2025.
\newblock URL
  \url{https://stripe.com/sessions/2025/applied-ai-delivering-on-growth}.

\bibitem[Wang et~al.(2021)Wang, Shivanna, Cheng, Jain, Lin, Hong, and
  Chi]{wang2021dcnv2}
Ruoxi Wang, Rakesh Shivanna, Derek~Z. Cheng, Sagar Jain, Dong Lin, Lichan Hong,
  and Ed~H. Chi.
\newblock {DCN V2}: Improved deep \& cross network and practical lessons for
  web-scale learning to rank systems.
\newblock In \emph{Proceedings of the Web Conference 2021}, pages 1785--1797,
  2021.
\newblock \doi{10.1145/3442381.3450078}.
\newblock URL \url{https://doi.org/10.1145/3442381.3450078}.

\bibitem[Yang et~al.(2025)Yang, Kautz, and Hatamizadeh]{yang2025gated}
Songlin Yang, Jan Kautz, and Ali Hatamizadeh.
\newblock Gated delta networks: Improving {Mamba2} with delta rule.
\newblock In \emph{International Conference on Learning Representations}, 2025.
\newblock URL
  \url{https://proceedings.iclr.cc/paper_files/paper/2025/hash/4904fad153f6434a7bcf04465d4be2cc-Abstract-Conference.html}.

\bibitem[Yano et~al.(2026)Yano, Kiyono, Kobayashi, Takase, and
  Suzuki]{yano2026wso}
Kazuki Yano, Shun Kiyono, Sosuke Kobayashi, Sho Takase, and Jun Suzuki.
\newblock Pre-training {LLM} without learning rate decay enhances supervised
  fine-tuning.
\newblock In \emph{International Conference on Learning Representations}, 2026.
\newblock URL \url{https://arxiv.org/abs/2603.16127}.

\bibitem[Yeh et~al.(2026)Yeh, Saini, Dai, et~al.]{yeh2026treasure}
Chin-Chia~Michael Yeh, Uday~Singh Saini, Xin Dai, et~al.
\newblock {TREASURE}: A transformer-based foundation model for high-volume
  transaction understanding.
\newblock In \emph{Proceedings of {ACM SIGKDD}}, volume~1, pages 2518--2527,
  2026.
\newblock \doi{10.1145/3770854.3783942}.
\newblock URL \url{https://doi.org/10.1145/3770854.3783942}.

\bibitem[Yoshida et~al.(2026)Yoshida, Braithwaite, Buga, and
  Foust]{yoshida2026benchmarking}
Arissa Yoshida, Daniel Braithwaite, Marcelo Buga, and Taylor Foust.
\newblock How we built a benchmarking framework to horizontally accelerate
  transaction model research.
\newblock Building Nubank, September 2026.
\newblock URL
  \url{https://building.nu.com/how-we-built-a-benchmarking-framework-to-horizontally-accelerate-transaction-model-research/}.
\newblock Published 3 September 2026.

\bibitem[Zanfelice et~al.(2026)Zanfelice, Braithwaite, Afriat, Tang, Gupta,
  Neves, Santos, Mazumder, Udagawa, Silva, and Ramanath]{smallcreditmodels}
Brian Zanfelice, D.~T. Braithwaite, Gabriel Afriat, Shao Tang, Aman Gupta,
  Leonardo Neves, André~Corrêa Santos, Rahul Mazumder, Hiroto Udagawa, Daniel
  Silva, and Rohan Ramanath.
\newblock {Small Credit Models: Task-Specialized Compression at Production
  Scale}.
\newblock Forthcoming manuscript, 2026.

\bibitem[Zhang and Sennrich(2019)]{zhang2019rmsnorm}
Biao Zhang and Rico Sennrich.
\newblock Root mean square layer normalization.
\newblock In \emph{Advances in Neural Information Processing Systems}, 2019.
\newblock URL \url{https://arxiv.org/abs/1910.07467}.

\bibitem[Zhao et~al.(2023)Zhao, Gu, Varma, Luo, Huang, Xu, Wright, Shojanazeri,
  Ott, Shleifer, Desmaison, Balioglu, Damania, Nguyen, Chauhan, Hao, Mathews,
  and Li]{zhao2023fsdp}
Yanli Zhao, Andrew Gu, Rohan Varma, Liang Luo, Chien-Chin Huang, Min Xu, Less
  Wright, Hamid Shojanazeri, Myle Ott, Sam Shleifer, Alban Desmaison, Can
  Balioglu, Pritam Damania, Bernard Nguyen, Geeta Chauhan, Yuchen Hao, Ajit
  Mathews, and Shen Li.
\newblock {PyTorch FSDP}: Experiences on scaling fully sharded data parallel.
\newblock arXiv:2304.11277, 2023.
\newblock URL \url{https://arxiv.org/abs/2304.11277}.

\end{thebibliography}
\end{document}